\documentclass[11pt,a4paper]{article}
\usepackage[T1]{fontenc}
\usepackage{lmodern}
\usepackage[margin=26mm,top=23mm,bottom=25mm]{geometry}
\usepackage{amsmath,amssymb,amsthm}
\usepackage{microtype,booktabs,xcolor}
\usepackage{tikz}
\definecolor{ink}{HTML}{223944}
\definecolor{tangent}{HTML}{AB602A}
\definecolor{link}{HTML}{075D65}
\usepackage[colorlinks=true,linkcolor=link,citecolor=link,urlcolor=link,
  pdfauthor={Aleksandr Karakulev, Prashant Singh},
  pdftitle={When Does Learning to Predict Imply Learning to Explain?
    Sharp Guarantees for Global Feature Importance}]{hyperref}

\theoremstyle{definition}
\newtheorem{theorem}{Theorem}
\newtheorem{proposition}{Proposition}
\newtheorem{corollary}{Corollary}
\newcommand{\E}{\mathbb E}
\newcommand{\PP}{\mathbb P}
\newcommand{\R}{\mathbb R}
\newcommand{\Var}{\operatorname{Var}}
\newcommand{\Risk}{\mathcal R}
\newcommand{\HH}{\mathcal H}
\newcommand{\ord}{\mathrm{ord}}
\newcommand{\sha}{\mathrm{Sh}}
\newcommand{\topic}[1]{\par\smallskip\textbf{#1}\enspace}
\newcommand{\BO}{Ba\~nuelos and Os\k{e}kowski}

\begin{document}

\begin{center}
  {\Large\bfseries When Does Learning to Predict Imply Learning to Explain?\par}
  \vspace{4pt}
  {\large Sharp Guarantees for Global Feature Importance\par}
  \vspace{7pt}
  {\large Aleksandr Karakulev\textsuperscript{1}\qquad
   Prashant Singh\textsuperscript{1,\,2}\par}
  \vspace{3pt}
  {\small \textsuperscript{1}\,Uppsala University, Sweden\qquad
   \textsuperscript{2}\,Science for Life Laboratory, Sweden\par}
\end{center}

\begin{abstract}
Is estimating feature importance harder than learning to predict?
We compare the two tasks on the same \(n\) examples labeled by an unknown
binary rule. In both tasks we know the input distribution and the class
of possible rules. A feature's contribution is the reduction in
optimal squared prediction error when we observe it. We consider both
a fixed order of observation and the average over all orders (Shapley
values). We derive matching minimax bounds in terms of
\(n\), the number of features and the size or VC dimension of the class.
Let \(r\) be the minimax probability of misclassifying a new example.
With enough features, even the best estimator of their contributions
has expected total absolute error of order \(r\ln(1/r)\) in the worst case.
With fewer features, the optimal error in estimating feature importance
can drop to order \(r\). We attain this rate by using a classifier's
mistakes on held-out examples to correct the estimated contributions.
\end{abstract}

\section{Introduction}\label{sec:intro}

Suppose that \(n\) labeled examples suffice to learn an accurate
classifier. Do they also suffice to tell us how much each feature
helps predict the label?

We could try to estimate the contribution of each feature directly
from the sample. If a continuous feature takes distinct values throughout
the sample, its observed value identifies the row and hence the label.
Under the empirical distribution this feature alone predicts the label
perfectly, even if it is independent of the label in the population.

An alternative is to train a classifier and ask how much each feature
helps predict \emph{its output}. Even when labels are scarce, we can
apply the classifier to as many unlabeled inputs as we have. Yet even
a few mistakes can change the contributions of many features. For a fixed
classifier with small prediction error \(p\), Theorem~\ref{thm:sum} gives a sharp
dimension-free bound of order \(p\ln(1/p)\) on the total absolute change
when predictions replace labels.

Could we avoid the logarithm by estimating the contributions directly
from the same labels? To find out, we fix the learning problem. An unknown
rule from a known class generates the labels. We take the input
distribution as given to isolate the cost of labels.\footnote{With an
unknown input distribution, the worst-case error in estimating feature
importance can stay bounded away from zero even when we know the true
rule (Appendix~\ref{app:unknown}).}
We minimize the worst-case error separately for each task, using the
same \(n\) labeled examples in both.

The answer depends on the number of features. With enough features,
the logarithmic gap between importance estimation and prediction is
unavoidable in the worst case (Theorem~\ref{thm:minimax}). This can happen
even with just two possible rules.

With fewer features, the two tasks can have the same minimax rate.
Yet the contributions of a classifier that attains the optimal prediction
rate can still incur the full logarithmic factor. Here it can pay to
train the classifier on fewer examples. A single mistake on a held-out
example can tell us which estimated contributions to raise and which to
lower.

\section{Problem formulation}\label{sec:setup}

Let \(X=(X_1,\ldots,X_d)\) be the features of a random example and
\(Y\in\{0,1\}\) its label. For a binary classifier \(h\), write \(T\)
for its \emph{prediction} and \(p\) for its \emph{prediction error},
\[
 T=h(X),\qquad p=\PP(Y\ne T).
\]
If \(h\) was learned from data, we condition on the training sample
and evaluate \(h\) on a fresh example. For now the features may be
dependent, the label may be noisy and the input distribution may be unknown.

A \emph{forecast} of a binary response estimates the probability that
it equals one. A feature can improve the forecast of \(Y\) even if
the predicted class stays the same. We measure this improvement
using squared loss, the binary Brier score~\cite{GR}. The classifier
itself may have been trained with any loss.

Our measure of feature importance is \emph{global}. We ask how much
observing a feature improves the forecast on average over the population.
Given the features in \(A\subseteq\{1,\ldots,d\}\), the optimal
squared risk for forecasting \(Y\) is
\[
 R_Y(A)=\inf_m\E[(Y-m(X_A))^2].
\]
The infimum over measurable forecasts is attained at
\(\E[Y\mid X_A]=\PP(Y=1\mid X_A)\). Without features the best
forecast is the constant \(\E Y\). By the law of total variance,
the gain over this constant is
\begin{equation}\label{eq:game}
 R_Y(\varnothing)-R_Y(A)=\Var(\E[Y\mid X_A]).
\end{equation}
Under squared loss, this gain is what Covert, Lundberg and
Lee~\cite[Eq.~(3)]{SAGE} call universal predictive power.
Define \(R_T(A)\) in the same way for the classifier's prediction.

Suppose we observe the features in a fixed order. Number them in
that order and put \(A_i=\{1,\ldots,i\}\), with \(A_0=\varnothing\).
For \(Q=Y,T\), the \emph{contribution} of feature \(i\) is
\begin{equation}\label{eq:drops}
 I_i(Q)=R_Q(A_{i-1})-R_Q(A_i).
\end{equation}
Write \(m_i=\E[Q\mid X_{A_i}]\). The residual \(Q-m_i\) has zero conditional
mean given \(X_{A_i}\), so it is orthogonal to \(m_i-m_{i-1}\).
Expanding the square of \(Q-m_{i-1}\) gives
\[
 I_i(Q)=\E[(m_i-m_{i-1})^2],\qquad
 \sum_{i=1}^d I_i(Q)=\Var(\E[Q\mid X])\le\Var(Q)\le1/4 .
\]
Thus a feature receives credit for changing the best forecast.
If the features determine \(Q\), the total gain is \(\Var(Q)\).

When all features are available at once, we may have no reason to favor
one order. For a permutation \(\pi\), let \(A\) be the set of features
preceding \(i\). The contribution of \(i\) in this order is
\(I_i^\pi(Q)=R_Q(A)-R_Q(A\cup\{i\})\).
Averaging gives the Shapley values of the explained variance~\cite{OP,SNS},
\begin{equation}\label{eq:sh}
 I^\sha(Q)=\frac{1}{d!}\sum_\pi I^\pi(Q).
\end{equation}
The gains telescope in every order, so averaging preserves the total gain.

We use the same convention for \(Y\) and \(T\). Our target is \(I(Y)\),
and \(I(T)\) is one possible estimate. Even a feature that \(h\) ignores
can help forecast \(T\) through dependence on other features.
The two vectors can allocate the same total gain quite differently.
We measure \emph{importance error} by summing absolute differences
across features. For the estimate \(I(T)\) this gives
\begin{equation}\label{eq:total}
 \|I(Y)-I(T)\|_1=\sum_{i=1}^d|I_i(Y)-I_i(T)|.
\end{equation}

\section{Related work}\label{sec:related}

Williamson and Feng~\cite[Theorem~1]{WF} study how much each feature
contributes to the best possible prediction of a response. With
\(R^2\) as the measure of predictiveness and all measurable predictors
allowed, their target is \(I^\sha(Y)/\Var(Y)\) for \(\Var(Y)>0\).
Under regularity conditions they prove joint asymptotic normality of
their estimates. For a single gain in~\eqref{eq:drops}, Zhang and
Janson~\cite[Eq.~(2.4) and Theorem~2.3]{ZJ} use a known conditional input law to give
an asymptotic lower confidence bound on its square root. We study how
the smallest worst-case error for the whole vector depends on sample size,
the number of features and the class of rules.

When \(Y\) is a function of \(X\), the entries of \(I^\sha(Y)\) are
the unnormalized Shapley effects of global sensitivity analysis~\cite{OP,SNS}.
For a failure indicator with \(\Var(Y)>0\), Il~Idrissi, Chabridon and Iooss~\cite{ICI}
study the normalized contributions as \emph{target Shapley effects}.
B\'enard et al.~\cite[Theorem~1]{SHAFF} prove consistency of a random
forest estimator under assumptions on the regression function and input
density. When we can run the model on simulated inputs, we can allocate
a budget of evaluations across subsets of features~\cite{BBD}. With
direct access to subset values, Musco and Witter~\cite{MW} bound the
number of queries needed to approximate the Shapley vector.

In our setting we can evaluate a fitted classifier on any input, but
we see the true labels only on a random sample. Gnasso~\cite[Eqs.~(3)--(5)]{Gnasso}
studies inference for \(I^\sha(T)\) given a fixed model and an unknown
input law. We know the input law, so we can compute \(I^\sha(T)\)
exactly. Even perfect knowledge of this vector leaves us with
the error \(\|I^\sha(T)-I^\sha(Y)\|_1\).

The effect of replacing a response by an approximation has been studied
for Sobol' indices~\cite{Panin} and individual Shapley effects~\cite{HP}.
For independent inputs, Hutchcroft et al.~\cite[Proposition~1]{HRT}
bound the total variation distance between normalized Shapley vectors
by the \(L_2\) distance between standardized responses. For balanced
binary functions of \(X\) this gives \(\sqrt p\) in~\eqref{eq:total}.
Theorem~\ref{thm:sum} gives \(p\ln(e/(2p))\) for \(0<p\le1/2\), even
for dependent inputs. If we know the full confusion matrix,
Theorem~\ref{thm:dc} gives the best bound for that matrix.

The same function of \(p\) appears in a sharp martingale inequality of
\BO~\cite[Corollary~2.1]{BO} (Appendix~\ref{app:convex}). An upper bound
that holds for every order carries over to Shapley values by the triangle
inequality. Sharpness need not carry over, since errors of opposite signs
can cancel. We show that binary responses can approach the bound even
after averaging. By Proposition~\ref{prop:dimension}, it takes more features
to incur the full logarithmic factor for Shapley values than for a fixed order.

To compute \(I^\sha(T)\), we evaluate the forecasts \(\E[T\mid X_A]\)
against \(T\). Evaluating them against \(Y\) gives the classifier's
Shapley additive global importance (SAGE) values~\cite[Sections~2.1 and~3.1]{SAGE}.
Under squared loss, our target \(I^\sha(Y)\) equals the SAGE vector
of the optimal forecast~\cite[Supplement~C]{SAGE}.
Paillard et al.~\cite[Theorem~4.10]{Paillard} relate errors in SAGE
estimation with permutations to differences in excess risk across
subsets. With conditional forecasts and squared loss, we show that
the classifier's SAGE values fall short of the true contributions
by at most \(p\) in total.

This removes the logarithm from the bias. Estimating the classifier's
SAGE values from held-out labels, however, introduces sampling error.
We use the prediction-powered mean estimator~\cite[Section~1.3]{PPI}.
Although a single mistake can affect all \(d\) contributions, we show
that the expected total sampling error grows at most as \(\sqrt d\)
(Proposition~\ref{prop:correction}).

Given a fitted classifier, we can use its contributions directly or
correct them with held-out labels. To see whether we can do better,
we consider all estimators based on the same \(n\) labels.
For both prediction and importance estimation the input law is known,
as in work on the label complexity of prediction~\cite{GPS,Asilis}.
Theorem~\ref{thm:minimax} and Corollary~\ref{cor:vc} give matching
minimax bounds for finite and VC classes. With enough features, even
the best estimator incurs the full logarithmic factor in the worst case.
With fewer features, correction can bring the importance error down to
the prediction rate.

\section{Stability under prediction error}\label{sec:transfer}

Replacing \(Y\) by \(T\) can change the optimal forecast based on
\emph{every} subset of features. Bounding the error in each contribution
separately would give a sum that grows with the number of features.
We bound the sum directly in terms of the prediction error \(p\).
We may assume \(p\le1/2\), since replacing
\(T\) by \(1-T\) changes \(p\) to \(1-p\) and leaves every optimal
squared~risk~\(R_T(A)\)~unchanged.

\begin{theorem}[Stability of feature importance]\label{thm:sum}
For \(0<p\le1/2\) and either choice of \(I\),
\begin{equation}\label{eq:omega}
 \boxed{\quad \|I(Y)-I(T)\|_1 \le \omega(p),
 \qquad \omega(p)=p\ln\frac{e}{2p}.\quad}
\end{equation}
Set \(\omega(0)=0\). For each \(0\le p\le1/2\), the supremum over all
finite dimensions and distributions is \(\omega(p)\).
\end{theorem}

When \(Y\) and \(T\) are balanced functions of \(X\), both contribution
vectors sum to \(1/4\). The \(\ell_1\) distance counts each transfer of
gain twice. At \(99\%\) accuracy the fraction of gain reassigned between
features can therefore approach \(2\omega(0.01)\approx9.82\%\).

Theorem~\ref{thm:sum} uses only the prediction error \(p\). We can sometimes
sharpen the bound if we know the full confusion matrix \(\mu_{yt}=\PP(Y=y,T=t)\).
We first prove Theorem~\ref{thm:dc}, which characterizes the best possible
bound \(W(\mu)\) on importance error given \(\mu\) alone. We then deduce
Theorem~\ref{thm:sum} by showing that
\[
 \max_{\mu:\,\mu_{01}+\mu_{10}=p} W(\mu)=\omega(p).
\]
To study \(W(\mu)\), fix an order and number the features accordingly. Write
\(H(A)=R_T(A)-R_Y(A)\) and \(H_i=H(A_i)\). By~\eqref{eq:drops},
\begin{equation}\label{eq:variation}
 I_i(Y)-I_i(T)=H_i-H_{i-1}.
\end{equation}
The importance error is the total variation of \(H_0,\ldots,H_d\).
In the balanced example, both risks fall from \(1/4\) to zero, but they
need not fall at the same steps. If one feature opens a gap of \(a\)
between the risks and the next closes it, the two features contribute
\(2a\) to the importance error. Appendix~\ref{app:tree} repeats this
pattern to approach the bound in Theorem~\ref{thm:sum}.

To relate \(H(A)\) to the confusion matrix, write \(P_AQ=\E[Q\mid X_A]\).
The optimal squared risk for a binary response is \(\E[(P_AQ)(1-P_AQ)]\).
Subtracting and factoring gives
\begin{equation}\label{eq:product}
 H(A)=\E\big[P_A(Y+T-1)\,P_A(Y-T)\big].
\end{equation}
Put \(Z=(Y+T-1,Y-T)\). On a correct prediction, the first coordinate
records the common class as a sign and the second is zero. On a mistake,
the first is zero and the sign of the second distinguishes a false
negative from a false positive. Thus \(\mu\) is the law of \(Z\).

\subsection{DC duality for a fixed confusion matrix}\label{sec:duality}

With the law of \(Z\) fixed, we can still vary how much each feature
reveals about \(Z\). Let \(M_i=P_{A_i}Z\) be its conditional mean after
observing the first \(i\) features.
With \(f(u,v)=uv\), equation~\eqref{eq:product} gives \(H_i=\E f(M_i)\).

If \(f\) were convex, the sequence \(\E f(M_i)\) would be
nondecreasing by conditional Jensen's inequality. The absolute increments
would then telescope. The product has curvature of both signs, but
it is a \emph{difference of convex functions} (DC). For example,
\(uv=(u+v)^2/4-(u-v)^2/4\). We can thus write \(H_i\) as the difference
of two nondecreasing sequences. Their combined increase bounds the
total variation of \(H_0,\ldots,H_d\).

For any convex \(g\), the sequence \(\E g(M_i)\) starts at \(g(\E Z)\)
and can rise at most to \(\E g(Z)\). Its total increase is therefore
bounded by the Jensen gap \(J_\mu(g)=\E g(Z)-g(\E Z)\). Minimizing the
sum of the two gaps gives the sharp bound. We need only define the
functions on \(K=\operatorname{conv}(\operatorname{supp}\mu)\), where the conditional means lie.
\begin{samepage}
\begin{theorem}[DC duality]\label{thm:dc}
For any confusion matrix \(\mu\) and either definition of importance,
\begin{equation}\label{eq:dc}
 \boxed{\displaystyle
 W(\mu)=
 \sup_{\substack{d,P_{X,Y,T}\\(Y,T)\sim\mu,\ T=h(X)}}
      \|I(Y)-I(T)\|_1
 =
 \min_{\substack{g_+-g_-=f\ \text{on }K\\g_+,g_-\ \text{convex}}}
       \big[J_\mu(g_+)+J_\mu(g_-)\big].}
\end{equation}
The supremum ranges over all finite dimensions and joint laws as
indicated. It is unchanged if the features take finitely many values
and determine \(Y\) and \(T\). The minimum is over real-valued functions.
\end{theorem}
\end{samepage}

\begin{proof}[Proof of Theorem~\ref{thm:dc}]
Fix a decomposition and put \(\psi=g_++g_-\). Since
\(\E[M_i\mid X_{A_{i-1}}]=M_{i-1}\), conditional Jensen applied to
\(\psi\pm f=2g_\pm\) gives
\begin{equation}\label{eq:cost}
 |I_i(Y)-I_i(T)|\le \E\psi(M_i)-\E\psi(M_{i-1}).
\end{equation}
Summing gives at most \(J_\mu(\psi)\), since \(M_0=\E Z\) and
\(\E\psi(M_d)\le\E\psi(Z)\). This last step allows the label to
remain uncertain given all the features. The same pair works in every
order, so
\begin{equation}\label{eq:average}
 \|I^\sha(Y)-I^\sha(T)\|_1
 \le \frac{1}{d!}\sum_\pi\|I^\pi(Y)-I^\pi(T)\|_1
 \le J_\mu(g_+)+J_\mu(g_-).
\end{equation}
For the converse, consider the largest variation we can still obtain
by revealing more features. Each new observation splits the current
conditional law into a mixture of possible next laws.
Appendix~\ref{app:duality} uses these splits to construct a convex pair
whose cost is at most the supremum for a fixed order.
Appendix~\ref{app:blocks} shows how to approach that same supremum
after averaging over orders.
\end{proof}

Thus for every confusion matrix the worst-case importance error is
the same for a fixed order and for Shapley values, provided we are free
to choose the number of features.

\subsection{The worst confusion matrix}\label{sec:balance}

\begin{proof}[Proof of Theorem~\ref{thm:sum}]
Fix \(0<p\le1/2\). We now maximize \(W(\mu)\) subject to
\(\mu_{01}+\mu_{10}=p\). Theorem~\ref{thm:dc} allows a different
decomposition for each \(\mu\). To bound \(W(\mu)\) for all these matrices
at once, we seek a single decomposition \(uv=g_+-g_-\) on the convex
hull of all four outcomes, the diamond \(|u|+|v|\le1\).

Interchanging the two classes sends \(Z\) to \(-Z\) and leaves both
\(p\) and \(f(u,v)=uv\) unchanged. This suggests taking \(g_+\) and
\(g_-\) even. Their sum \(\psi=g_++g_-\) then takes the same value at
both correct outcomes \((\pm1,0)\), and likewise at both mistakes
\((0,\pm1)\). By Theorem~\ref{thm:dc},
\[
 W(\mu)\le J_\mu(\psi)
 =(1-p)\psi(1,0)+p\psi(0,1)-\psi(\E_\mu Z).
\]
Only the term we subtract can vary with \(\mu\). Since \(\psi\) is
convex and even, it is smallest at zero. We can set \(\psi(0,0)=0\)
by subtracting a constant, which leaves the Jensen gap unchanged.
Let \(\mu_p\) assign probability \((1-p)/2\) to each correct outcome
and \(p/2\) to each mistake. Then \(Y\) and \(T\) are balanced, so
\(\E_{\mu_p}Z=0\). It follows that
\[
 J_\mu(\psi)\le J_{\mu_p}(\psi)=(1-p)\psi(1,0)+p\psi(0,1).
\]

We now want to make this weighted average small while keeping
\(g_\pm=(\psi\pm uv)/2\) convex. The table gives two choices for
\(0<b\le1\). For the quadratic in the first row,
\(\psi\pm uv=(bu\pm v)^2/(2b)\). Appendix~\ref{app:convex} constructs
the nonlinear function in the second row.
\begin{center}
\begin{tabular}{@{}lcc@{}}
\toprule
Choice of \(\psi\) & Correct prediction \(\psi(1,0)\) & Mistake \(\psi(0,1)\)\\
\midrule
Quadratic \((bu^2+v^2/b)/2\) & \(b/2\) & \(1/(2b)\)\\
Nonlinear \(\psi_b\) & \(b/2\) & \(b/2+\ln(1/b)\)\\
\bottomrule
\end{tabular}
\end{center}
The first row gives \(J_{\mu_p}(\psi)=((1-p)b+p/b)/2\). Its minimum,
at \(b=\sqrt{p/(1-p)}\), is \(\sqrt{p(1-p)}\), the best bound from
any quadratic decomposition (Appendix~\ref{app:convex}).

When mistakes are rare, most of the weight falls on \(\psi(1,0)=b/2\),
so we want \(b\) small. As \(b\) decreases, \(\psi(0,1)\) grows like
\(1/b\) in the first row and only like \(\ln(1/b)\) in the second.
Substituting the second row gives
\[
 J_{\mu_p}(\psi_b)=(1-p)\frac b2+p\left(\frac b2+\ln\frac1b\right)
 =\frac b2+p\ln\frac1b .
\]
The minimum occurs at \(b=2p\), giving \(W(\mu)\le p\ln(e/(2p))=\omega(p)\).

Appendix~\ref{app:proof} constructs examples with confusion matrix
\(\mu_p\) and importance error approaching
\(\omega(p)\), even for independent features and after averaging over
orders. Thus \(\omega(p)\le W(\mu_p)\) by the definition of the supremum.
Combining the bounds gives
\[
 W(\mu)\le J_\mu(\psi_{2p})\le J_{\mu_p}(\psi_{2p})
 =\omega(p)\le W(\mu_p).
\]
Taking \(\mu=\mu_p\) forces equality throughout. Thus \(W(\mu_p)=\omega(p)\)
and \(\psi_{2p}\) is optimal for \(\mu_p\). At \(p=0\) the vectors agree.
\end{proof}

We can use class frequencies to improve the bound. Suppose
\(\PP(Y=1)=\PP(T=1)=a\) with \(0<a<1\). Then \(\E Z=(2a-1,0)\), so
\(\psi_b(\E Z)=b(2a-1)^2/2\) by~\eqref{eq:psi}. Hence
\(W(\mu)\le J_\mu(\psi_b)=2a(1-a)b+p\ln(1/b)\). For \(0<p\le 2a(1-a)\), choose
\(b=p/[2a(1-a)]\) to obtain
\[
 \frac{W(\mu)}{2a(1-a)}\le b\ln(e/b).
\]
Here \(2a(1-a)\) is the prediction error of an independent guess
that equals one with probability \(a\). When \(X\) determines \(Y\), the left side bounds the fraction of
gain reassigned. Thus the same accuracy gives a weaker relative
guarantee for rare classes.

\section{Dependence on the number of features}\label{sec:dimension}

Theorem~\ref{thm:sum} gives the same sharp bound for a fixed order and
for Shapley values. Can averaging over orders help when the number of
features is fixed?

Let \(W_d^\ord(p)\) and \(W_d^\sha(p)\) be the suprema of~\eqref{eq:total}
at prediction error \(p\) for a fixed order and for Shapley values,
respectively. We allow any distribution on \(\R^d\) and take \(Y\)
and \(T\) to be measurable binary functions of \(X\).

Throughout, \(a\lesssim b\) and \(b\gtrsim a\) both mean \(a\le Cb\)
for an absolute constant \(C>0\). We write \(a\asymp b\) if
\(a\lesssim b\) and \(b\lesssim a\).

\begin{proposition}[Finite-dimensional stability]\label{prop:dimension}
For \(d\ge1\), \(0<p\le1/2\), and \(L_p=1+\ln(1/(2p))\),
\begin{equation}\label{eq:dim}
 \begin{aligned}
 W_d^\ord(p)&\asymp p\min\{d,L_p\},\\
 W_d^\sha(p)&\asymp p\min\{\sqrt d,L_p\}.
 \end{aligned}
\end{equation}
The upper bounds also hold for noisy labels and arbitrary feature spaces.
\end{proposition}

For fixed \(d\), both worst-case errors decrease linearly in \(p\) as \(p\downarrow0\).
Now fix \(p\) and suppose \(d\le L_p\). We can go from \(d\) features in a
fixed order to \(d^2\) features with Shapley values while keeping the
same worst-case guarantee up to constant factors.

On a given population, the error in the Shapley values can exceed the
error in a particular order, even though~\eqref{eq:average} bounds it
by the \emph{average} error across orders.

\begin{proof}[Proof of Proposition~\ref{prop:dimension}]
Put \(p_A=\PP(Y\ne T\mid X_A)\). The two factors inside the expectation
in~\eqref{eq:product} have absolute values at most \(1-p_A\) and \(p_A\).
Thus the risk difference for any subset satisfies
\begin{equation}\label{eq:single}
 |H(A)|\le \E[p_A(1-p_A)]\le p(1-p).
\end{equation}
In a fixed order, summing the \(d\) absolute changes in \(H\)
gives at most \(2dp(1-p)\).

For the average, write \(\varphi(F)\) for the Shapley vector of any set
function \(F\). We will show that for every constant \(c\),
\begin{equation}\label{eq:operator}
 \|\varphi(F)\|_2\le\pi\max_A|F(A)-c|.
\end{equation}
Since \(I^\sha(Y)-I^\sha(T)=\varphi(H)\) by~\eqref{eq:variation}, this
gives \(\|\varphi(H)\|_1\le\sqrt d\,\|\varphi(H)\|_2\le\pi\sqrt d\,p(1-p)\).
Combine each bound with~\eqref{eq:omega}.

To prove~\eqref{eq:operator}, give the features independent uniform
arrival times on \([0,1]\). Let \(B_i\) indicate arrival by \(t\), and
\(A_t\) collect the arrivals. Conditioning on the arrival time of \(i\)
gives Owen's formula~\cite{Owen},
\begin{equation}\label{eq:arrival}
 \varphi_i(F)=\int_0^1\frac{\E[(F(A_t)-c)(B_i-t)]}{t(1-t)}\,dt .
\end{equation}
The integrand is the difference of the means of \(F(A_t)\) given
\(B_i=1\) and \(B_i=0\). For any unit vector \(a\), independence gives
\(\E(\sum_i a_i(B_i-t))^2=t(1-t)\). Multiplying by \(a_i\), summing
and applying Cauchy--Schwarz bounds \(a^\top\varphi(F)\) by
\(\max_A|F(A)-c|\int_0^1 [t(1-t)]^{-1/2}\,dt\). The integral is \(\pi\).

Appendix~\ref{app:dim} proves the matching lower bounds. For \(d\ge2\),
a single pair of balanced rules suffices for both. The construction uses
readings from two channels. In alternating order, the numbers of readings
from the two channels differ by at most one. Halfway through a random
order, their difference is typically of order \(\sqrt d\).
\end{proof}

\section{Learning feature importance from labels}\label{sec:learning}

Theorem~\ref{thm:sum} gives a sharp bound on the error we can incur
by using a classifier's contributions. It leaves open how well we
could estimate the true contributions from the same training labels.

We minimize the two worst-case errors separately on the same \(n\ge1\)
independent pairs \((X,Y)\). Here \(Y=h_*(X)\) for an unknown \(h_*\)
in a known finite class \(\HH\) of measurable binary rules. Given \(P_X\),
we can compute \(I_P(h)=I(h(X))\) exactly
(Appendix~\ref{app:unknown} treats unknown \(P_X\)). To isolate the cost of
labels, we allow randomized algorithms with no computational limits in either task.

\subsection{Two possible rules}\label{sec:two}

The logarithmic gap can persist even with just two rules. In this case
we can measure exactly how much the same uncertainty costs in each task.

In Section~\ref{sec:dimension}, one rule generated the labels and the other
predicted them. Now we know the pair \(\HH=\{h_0,h_1\}\), but either rule could be true.
Write \(I_j=I_P(h_j)\) and \(p=\PP_X(h_0(X)\ne h_1(X))\).

\begin{proposition}[Two known rules]\label{prop:pair}
The minimax expected errors are
\begin{equation}\label{eq:bridge}
 \frac{(1-p)^n}{2}\cdot
 \begin{cases}
 p & \text{for prediction},\\
 \|I_0-I_1\|_1 & \text{for importance estimation}.
 \end{cases}
\end{equation}
\end{proposition}

\begin{proof}
Give the rules equal prior probability. One disagreement identifies the
true rule. With probability \((1-p)^n\) both fit the sample and remain
equally likely. Any classifier then errs half the time where they disagree,
and the triangle inequality gives expected importance error at least
\(\|I_0-I_1\|_1/2\). Choosing uniformly among the rules that fit attains both bounds.
\end{proof}
Each additional label multiplies both minimax errors by \(1-p\).
For a fixed pair with \(0<p<1\), the ratio of importance error to prediction
error remains \(\|I_0-I_1\|_1/p\). Thus the logarithmic gap from
Section~\ref{sec:dimension} can persist even when we use the labels optimally.

For a pair of rules on sixteen binary features, this ratio is about
\(4.5\) in a fixed order at \(p=0.01\) (Figure~\ref{fig:sensors}
in Appendix~\ref{app:dim}).

Choosing the wrong rule costs little when \(p\) is small and is unlikely
when \(np\) is large. The hardest pairs have \(p\asymp 1/n\).
Take the supremum of each minimax error over input laws and pairs of rules
in \(d\) dimensions. Proposition~\ref{prop:dimension} then gives (Appendix~\ref{app:two})
\[
 \frac{\text{worst-case importance error}}{\text{worst-case prediction error}}
 \asymp
 \begin{cases}
  \min\{d,1+\ln n\} &\text{for a fixed order},\\
  \min\{\sqrt d,1+\ln n\} &\text{for Shapley values}.
 \end{cases}
\]

\subsection{From two rules to many}\label{sec:many}

With two rules, estimating importance can be logarithmically harder than
learning to predict. As the class grows, prediction itself can become
harder. What happens to the gap?

Given \(P_X\) and \(\HH\), let \(\widehat I\) be \emph{any} estimator of
\(I_P(h_*)\) based on the \(n\) labeled examples. It need not fit a
classifier. For prediction, let \(h\) be any classifier learned from
the same examples and write \(p(h)=\PP_X(h(X)\ne h_*(X))\).
The minimax errors for importance estimation and prediction are
\[
 \Risk_n(P_X,\HH)=\inf_{\widehat I}\sup_{h_*\in\HH}\E\|\widehat I-I_P(h_*)\|_1,
 \qquad
 r_n(P_X,\HH)=\inf_h\sup_{h_*\in\HH}\E p(h).
\]
For \(M\ge2\), we take the worst case over input laws on \(\R^d\)
and classes of at most \(M\) rules,
\begin{equation}\label{eq:experiment}
 \Risk_{n,d}(M)=\sup_{P_X,\,1\le|\HH|\le M}\Risk_n(P_X,\HH),
 \qquad
 r=\sup_{P_X,\,1\le|\HH|\le M}r_n(P_X,\HH).
\end{equation}

In Proposition~\ref{prop:pair}, the classifier \(h\) used for prediction
also gave an optimal estimate \(\widehat I=I_P(h)\).
We therefore start with any \emph{consistent} rule \(h\in\HH\), one
that fits all \(n\) labels. Section~\ref{sec:price} compares the worst-case
error of \(I_P(h)\) with the best possible error \(\Risk_{n,d}(M)\)
in~\eqref{eq:experiment}.

Since \(2^k\) rules can encode \(k\) binary choices, write
\begin{equation}\label{eq:k}
 k=\min\{n,\lfloor\log_2 M\rfloor\},\qquad q=k/n,\qquad L=\ln(e/q).
\end{equation}
A fixed rule with \(p(h)>t\) fits the sample with probability at most
\(e^{-nt}\). By a union bound, the chance that any such rule fits is at most \(Me^{-nt}\).
Integrating gives \(\E p(h)\le\min\{1,(1+\ln M)/n\}\lesssim q\).
Thus every consistent choice attains the prediction rate \(r\asymp k/n\)
(Appendix~\ref{app:learning}).

For importance, put \(\Omega(t)=\omega(\min\{t,1/2\})\).
By Theorem~\ref{thm:sum} and the same union bound, with probability
at least \(1-\delta\), every consistent rule satisfies
\begin{equation}\label{eq:pac}
 \|I_P(h)-I_P(h_*)\|_1
 \le\Omega(p(h))\le\Omega\left(\frac{\ln(M/\delta)}{n}\right),
 \quad 0<\delta<1.
\end{equation}
For the minimax comparison, take expectations in the first inequality
in~\eqref{eq:pac}, which holds for every sample. Concavity gives
\(\E\Omega(p(h))\le\Omega(\E p(h))\lesssim qL\).
Combining this with Proposition~\ref{prop:dimension} and the trivial
bound \(1/2\) for \(p(h)>1/2\) yields
\begin{equation}\label{eq:plain}
 \E\|I_P(h)-I_P(h_*)\|_1\lesssim
 \begin{cases}
 q\min\{\sqrt d,L\}&\text{for Shapley values},\\
 q\min\{d,L\}&\text{for a fixed order}.
 \end{cases}
\end{equation}
For \(d\ge2\), both bounds are sharp under consistency alone
(Appendix~\ref{app:erm}).

\section{Minimax estimation of feature importance}\label{sec:price}

The gap can disappear. For \(L^2\le d\le k\), the error in a consistent
rule's Shapley values can be of order \(Lk/n\). Yet for all \(d\le k\),
we can estimate the true Shapley values at the prediction rate \(k/n\).
Our estimator \(\widehat I\) uses some labels to fit \(h\) and the rest
to correct \(I_P(h)\).

\subsection{Correcting the estimated contributions}\label{sec:correct}

Recall from Section~\ref{sec:setup} that a feature's contribution is the
reduction in optimal squared risk when we observe it. To compute
\(I_P(h)\) we use the classifier's prediction \(T=h(X)\) twice, first
to form the forecasts \(P_Ah=\E[T\mid X_A]\) and then to evaluate them.

Fix \(h\) and an order of the features. Let \(A\) be the set preceding
\(i\) and \(B=A\cup\{i\}\). Observing \(i\) changes the forecast of
\(T\) from \(a=P_Ah\) to \(b=P_Bh\). By~\eqref{eq:drops},
\[
 I_{P,i}(h)=I_i(T)=R_T(A)-R_T(B)=\E G_i(T,X),
\]
where \(G_i(T,X)=(T-a)^2-(T-b)^2\) is the gain on one example.
To see how much \(i\) helps predict the true label, we can keep
the same forecasts and measure their gain against \(Y\),
\[
 G_i(Y,X)=(Y-a)^2-(Y-b)^2.
\]
These forecasts are optimal for \(T\). To compare \(\E G_i(Y,X)\)
with the true contribution \(I_{P,i}(h_*)=I_i(Y)\), we compute the
extra risk of using each forecast for \(Y\).

Write \(\varepsilon=h_*-h\).
For any set \(S\) of features, the optimal forecast of \(Y\) given
\(X_S\) is \(P_Sh_*=P_Sh+P_S\varepsilon\).
Since \(Y-P_Sh_*\) has mean zero given \(X_S\), the extra risk of using
\(P_Sh\) is the mean squared difference between the two forecasts,
\[
 \E[(Y-P_Sh)^2]=R_Y(S)+\E[(P_S\varepsilon)^2].
\]
Subtracting the identity for \(B\) from that for \(A\) gives
\[
 I_{P,i}(h_*)-\E G_i(Y,X)
 =\E[(P_B\varepsilon)^2]-\E[(P_A\varepsilon)^2]=I_{P,i}(\varepsilon).
\]
Both forecasts of \(\varepsilon(X)\) have the same mean, so the difference
of their second moments is the increase in explained variance.
The last equality follows from~\eqref{eq:game}--\eqref{eq:drops},
which hold for any square-integrable response.

Thus the gain we miss is exactly the contribution of feature \(i\)
to forecasting the classifier's signed error \(\varepsilon(X)=Y-T\).
The missing gains are nonnegative and sum to
\[
 \sum_i I_{P,i}(\varepsilon)=\Var(\varepsilon(X))
 \le\E[\varepsilon(X)^2]=p(h).
\]
For both a fixed order and Shapley values, the total absolute bias
is at most \(p(h)\), with no logarithmic factor.

We could estimate \(\E G_i(Y,X)\) by averaging the gains on held-out
examples. Even if \(h\) predicts perfectly, these gains can vary from
one example to the next. Since we know \(\E G_i(T,X)=I_{P,i}(h)\)
exactly from \(P_X\), we need only average the difference
\[
 G_i(Y,X)-G_i(T,X)=2(Y-T)(b-a).
\]
This difference vanishes whenever the classifier is right. On a mistake,
feature \(i\) gets more credit if it moved the forecast toward \(Y\)
and less if it moved the forecast away. Writing \(\Delta_i h=b-a\)
for the change in the forecast, we have
\begin{equation}\label{eq:expansion}
 I_{P,i}(h_*)=
 \underbrace{I_{P,i}(h)+2\E[\varepsilon(X)(\Delta_i h)(X)]}_{\E G_i(Y,X)}
 +I_{P,i}(\varepsilon).
\end{equation}
For Shapley values we average \(G_i\) and \(\Delta_i h\) over orders.
Since the missing gains \(I_{P,i}(\varepsilon)\) sum to at most \(p(h)\),
we keep the two terms under the brace in~\eqref{eq:expansion}.
Only the second requires held-out labels.

For \(n\ge2\), we fit a consistent \(h\) on the first \(\lfloor n/2\rfloor\)
examples. Since \(Y-h(X)\) vanishes on this sample, we average over
the remaining \(m\) examples. With \(\mathbb P_m\) denoting this average, we set
\begin{equation}\label{eq:correct}
 \widehat I_i=I_{P,i}(h)
      +2\mathbb P_m\big[(Y-h(X))(\Delta_i h)(X)\big].
\end{equation}
This is the prediction-powered mean estimator~\cite[Section~1.3]{PPI}
of \(G_i(Y,X)\) (Appendix~\ref{app:prior}). Since the held-out examples
are independent of \(h\), it is unbiased for \(\E[G_i(Y,X)\mid h]\).

To bound the sampling error in~\eqref{eq:correct}, we return to the effect
of averaging over orders in Section~\ref{sec:dimension}. A single mistake
can affect all \(d\) estimates, but for Shapley values the vector of
corrections from one example has Euclidean norm at most \(\pi\).

\begin{proposition}[Importance error after correction]\label{prop:correction}
Conditional on the fitted classifier, let \(p=p(h)\) be its prediction error.
For Shapley values, the estimator~\eqref{eq:correct} satisfies
\begin{equation}\label{eq:variance}
 \E[\|\widehat I-I_P(h_*)\|_1\mid h]
 \le p+\pi\sqrt{dp/m}.
\end{equation}
For a fixed order the second term can be replaced by
\(2\sqrt{(dp/m)\min\{d,\ln(e/p)\}}\), interpreted as zero at \(p=0\).
\end{proposition}

\begin{proof}
Condition on \(h\). Write \(\Delta h(x)=((\Delta_i h)(x))_{i=1}^d\), so
one held-out example contributes the correction vector
\(C(X)=2\varepsilon(X)\Delta h(X)\). In Section~\ref{sec:dimension} we
applied~\eqref{eq:operator} to a difference of risks. Here we apply it to
the forecast \(F_x(A)=(P_Ah)(x)\) at a single input \(x\).
Averaging the changes in this forecast over orders gives the Shapley vector
\(\Delta h(x)=\varphi(F_x)\). Since all the forecasts lie in \([0,1]\)
for \(P_X\)-almost every \(x\),
\[
 \|\Delta h(x)\|_2\le\pi\max_A|F_x(A)-1/2|\le\pi/2.
\]
Thus \(C(X)\) vanishes on correct predictions and has length at most \(\pi\)
on mistakes. For the average \(\bar C\) of the \(m\) independent corrections,
\[
 \E\|\bar C-\E_X C\|_2^2
 \le \frac{1}{m}\E_X\|C\|_2^2\le\frac{\pi^2p}{m}.
\]
By Cauchy--Schwarz,
\(\E\|\bar C-\E_X C\|_1\le\sqrt{d\,\E\|\bar C-\E_X C\|_2^2}\le\pi\sqrt{dp/m}\).
Adding the bias bound gives~\eqref{eq:variance}.
In a fixed order the forecast can move back and forth many times on one
input. Appendix~\ref{app:variation} controls these changes on mistakes.
\end{proof}

Appendix~\ref{app:devices} compares the corrected estimator with the
Shapley values of a classifier trained on all \(n\) labels. In that
example, reserving half the labels for correction reduces the maximum
expected importance error over the class by more than half. For some
rules the classifier's mistakes tend to cancel when we compute its
Shapley values, and using all the labels for training works better.

\subsection{The minimax rates}\label{sec:combine}

Fitting \(h\) on half the sample still gives \(\E p(h)\lesssim k/n\).
Taking expectations in Proposition~\ref{prop:correction} and using
concavity of the square root and of \(p\ln(e/p)\) yields
\begin{equation}\label{eq:correctedrate}
 \E\|\widehat I-I_P(h_*)\|_1\lesssim
 \begin{cases}
 (k+\sqrt{dk})/n&\text{for Shapley values},\\
 (k+\sqrt{dk\min\{d,L\}})/n&\text{for a fixed order}.
 \end{cases}
\end{equation}
For \(d\le k\), we have \(\sqrt{dk}\le k\), so the corrected Shapley
estimates attain the prediction rate \(k/n\). For large \(d\), the bound
in~\eqref{eq:plain} for \(I_P(h)\) can be smaller. We choose between the
two estimates using \(n,d,M\) alone. For \(n=1\) use \(I_P(h)\).

\begin{theorem}[Minimax rates]\label{thm:minimax}
Let \(n\ge1,\ d\ge2,\ M\ge2\). Suppose the input distribution is known and the
labels are generated by a member of a known class of at most \(M\)
binary rules. With \(k=\min\{n,\lfloor\log_2 M\rfloor\}\) and
\(L=\ln(en/k)\), the minimax importance errors in~\eqref{eq:experiment} satisfy
\begin{equation}\label{eq:minimax}
 \boxed{\quad\begin{aligned}
 \Risk_{n,d}^{\sha}(M)&\asymp
   \frac{k+\min\{kL,\sqrt{dk}\}}{n},\\[4pt]
 \Risk_{n,d}^{\ord}(M)&\asymp
   \frac{k+\min\{kL,\sqrt{dk\min\{d,L\}}\}}{n}.
 \end{aligned}\quad}
\end{equation}
\end{theorem}

\begin{proof}[Proof of Theorem~\ref{thm:minimax}]
Choose the smaller bound in~\eqref{eq:plain} and~\eqref{eq:correctedrate}.
For the first lower bound, Appendix~\ref{app:learning} hides which
of two features determines the label on a set of probability
proportional to \(k/n\). Even after \(n\) observations this choice
remains uncertain with constant probability, at a cost of order \(k/n\).

For the second, encode \(k\) binary choices, each with a constant
chance of remaining unresolved. Give each its own block of \(t\)
features. At disagreement \(k/(2n)\), Proposition~\ref{prop:dimension}
gives an \(\ell_1\) distance between Shapley vectors of order \((k/n)\min\{\sqrt t,L\}\) per
block. Weighting each by \(1/k\) and summing yields \(kL/n\) once
\(t\) reaches order \(L^2\). This explains the threshold \(d\asymp kL^2\).

With fewer features, several choices share a block. Its contributions
depend on the sum of those choices. The uncertainty grows as the square root
of their number (Appendices~\ref{app:grouped}--\ref{app:size}).
In both constructions every rule is balanced, so the learner knows
the total gain \(1/4\). Only its allocation is unknown.
\end{proof}

The upper bound uses class size only to control prediction error.
We can therefore treat infinite classes as well.

\begin{corollary}[VC classes]\label{cor:vc}
Let \(n\ge1,\ d\ge2\) and let \(v\ge1\) be an integer. In~\eqref{eq:experiment}
let \(\HH\) range over all nonempty classes of Borel binary rules with
VC dimension at most \(v\). Both rates in~\eqref{eq:minimax} hold with
\(k=\min\{n,v\}\) and \(L=\ln(en/k)\).
\end{corollary}

\begin{proof}
The one-inclusion algorithm of Haussler, Littlestone and
Warmuth~\cite{HLW} gives expected prediction error at most
\(v/(m+1)\) from \(m\) labels. On half the sample or on the full
sample this gives \(\E p(h)\lesssim k/n\). This suffices
for~\eqref{eq:plain} and~\eqref{eq:correctedrate} even if
\(h\notin\HH\). Each lower bound
uses only \(2^k\) rules, hence a class of VC dimension at most \(k\).
Appendix~\ref{app:vc} gives the measurability details.
\end{proof}

Under either bound on the class, the minimax prediction error is
\(r\asymp k/n\) (Appendix~\ref{app:learning} and the preceding proof).
For Shapley values, the minimax importance error \(\Risk^\sha\) satisfies
\[
 \frac{\Risk^{\sha}}{r}
 \asymp 1+\min\{\sqrt{d/k},L\}.
\]
For two rules, \(k=1\), and we recover the Shapley bound in Section~\ref{sec:two}.

If \(k=n\), both errors are of constant order. For \(k<n\), the table compares
the minimax error for Shapley values with the minimax prediction error
\(r\asymp k/n\). Here \(L=\ln(en/k)\).
\begin{center}
\renewcommand{\arraystretch}{1.2}
\begin{tabular}{@{}llll@{}}
 \toprule
 Features & Importance error \(\Risk^\sha\) & \(\Risk^\sha/r\) & Optimal up to constants\\
 \midrule
 \(2\le d\le k\) & \(k/n\) & \(1\) & Correct \(I_P(h)\)\\
 \(k<d< kL^2\) & \(\sqrt{dk}/n\) & \(\sqrt{d/k}\) & Correct \(I_P(h)\)\\
 \(d\ge kL^2\) & \(kL/n\) & \(L\) & Use \(I_P(h)\) directly\\
 \bottomrule
\end{tabular}
\end{center}
For \(d\le k\) the correction brings the importance error down to the
prediction rate. In the middle regime the sampling error in the correction
determines the rate. The full logarithmic factor appears at \(d\asymp kL^2\)
for Shapley values and at \(d\asymp kL\) for a fixed order.

In this last regime we can use \(I_P(h)\) directly if \(\E p(h)\lesssim k/n\).
Under the class size bound this holds for every consistent rule.
Under the VC dimension bound, consistency alone gives no such guarantee,
even for finite classes (Appendix~\ref{app:vcerm}).

\subsection{One classifier for both tasks}\label{sec:erm}

In Section~\ref{sec:correct} we trained a classifier \(h\) on half
the sample and used its mistakes on the other half to estimate
feature importance. The correction requires the held-out examples
to be independent of \(h\). Once we have \(\widehat I\), we can use
it together with all \(n\) labels to choose the final classifier
\(h^\dagger\).

For a finite class, let \(V(S)\) be the rules that fit the full sample \(S\).
By Section~\ref{sec:many}, any choice from \(V(S)\) attains the
prediction rate.\footnote{For a given class, requiring the chosen rule
to attain the \emph{exact} minimax prediction error can limit the
accuracy of its contributions (Appendix~\ref{app:erm}).}
We can therefore choose the rule whose contributions are closest to
\(\widehat I\),
\[
 h^\dagger\in\arg\min_{h\in V(S)}\|I_P(h)-\widehat I\|_1 .
\]
Since \(h_*\in V(S)\), the chosen contributions are at least as
close to \(\widehat I\) as the true ones. The triangle inequality gives
\(\|I_P(h^\dagger)-I_P(h_*)\|_1\le 2\|\widehat I-I_P(h_*)\|_1\).
Thus if \(\widehat I\) attains the rate in Theorem~\ref{thm:minimax},
\(h^\dagger\) attains both minimax rates. For VC classes we
also control disagreement with an accurate classifier
(Appendix~\ref{app:joint}).

\section{Discussion}\label{sec:discussion}

We asked whether a sample large enough to train an accurate classifier
also suffices to estimate feature importance. Suppose we train a
classifier that attains the optimal prediction rate and report how
much each feature helps predict its output. The total error in these
contributions can exceed the prediction error by a logarithmic factor.
With enough features, no estimator based on the same labels can avoid
this factor in the worst case. The classifier's own contributions
are then optimal up to constants.

With fewer features, we can sometimes close the entire gap by using
the same labels differently. We set aside part of the sample to see
where the classifier goes wrong. Each mistake on a held-out example
tells us which features moved the forecast toward the true label and
which moved it away. Adjusting their contributions accordingly can
bring the error in the Shapley values down to the prediction rate.

We took the input distribution as given to isolate the cost of labels.
In a simulation study, for instance, we may choose how to sample the
inputs while each label requires an expensive run. If the input law is
unknown, the worst-case importance error can stay bounded away from
zero even when we know the true rule (Appendix~\ref{app:unknown}).
The rule tells us how to predict from all the features. To measure
their contributions, we also need to know how well we could predict
from just some of them.

\begingroup
\small\raggedright
\noindent\textbf{Acknowledgments.} We used OpenAI Codex for mathematical
discussions, particularly in developing counterexamples and proving lower
bounds, as well as for literature searches, consistency checks, and
editorial assistance.\par
\endgroup

\appendix
\section{Finding a convex pair for the product}\label{app:convex}

\subsection{Quadratic decompositions}

For \(f(u,v)=uv\) write \(g_\pm=(\psi\pm f)/2\).
For the balanced confusion matrix \(\mu_p\), we have \(\E Z=0\) and
\(\E Z_1^2=1-p,\ \E Z_2^2=p,\ Z_1Z_2=0\).
For quadratic \(\psi\), omit affine terms, which have zero Jensen gap, and write \(\psi=(\alpha u^2+2cuv+\beta v^2)/2\).
The two Hessians must be positive semidefinite, so
\(\alpha,\beta\ge0\) and \(\alpha\beta\ge(1+|c|)^2\). Hence
\[
 J_{\mu_p}(\psi)=\tfrac12\big[(1-p)\alpha+p\beta\big]
 \ge \sqrt{p(1-p)}.
\]
Equality holds with \(c=0\), \(\alpha=\sqrt{p/(1-p)}\) and
\(\beta=1/\alpha\). For rare mistakes even this best quadratic bound
is much larger than the bound in Theorem~\ref{thm:sum}.

\subsection{A nonlinear decomposition}

For \(0<b\le1\) set \(s=|u|\), \(t=|v|\) and define on \(|u|+|v|\le1\)
\begin{equation}\label{eq:psi}
 \psi_b(u,v)=
 \begin{cases}
  (bs^2+t^2/b)/2, &t\le b(1-s),\\[3pt]
  b/2+t\ln\dfrac{t}{b(1-s)}-st,&t>b(1-s).
 \end{cases}
\end{equation}
Here \(\psi_b(0,0)=0\), \(\psi_b(\pm1,0)=b/2\) and
\(\psi_b(0,\pm1)=b/2+\ln(1/b)\). We explain the choice of the second
branch before checking convexity.

Work first in the positive quadrant, writing \(s=u\), \(t=v\).
For the quadratic \(\psi=(bs^2+t^2/b)/2\) we have
\[
 F(s,t):=\psi(s,t)+st=\frac{(bs+t)^2}{2b}.
\]
Thus \(F=b/2\) on the line \(t=b(1-s)\) joining \((1,0)\) to \((0,b)\).
Keep the quadratic below this line. Above it, try making \(F\) affine on
each line segment from \((1,0)\) to \((0,z)\), \(b\le z\le1\).
This gives
\[
 F(s,t)=b/2+(1-s)A(z),\qquad z=\frac{t}{1-s},\qquad A(b)=0 .
\]
For the reflection of \(\psi=F-st\) to be continuously differentiable
across \(s=0\), its derivative in \(s\) must vanish there.
Differentiating at fixed \(t\) gives
\[
 -A(z)+zA'(z)-z=0,\qquad
 \left(\frac{A(z)}z\right)'=\frac1z .
\]
Hence \(A(z)=z\ln(z/b)\), giving the second line of~\eqref{eq:psi}.

\subsection{Checking the two convexity conditions}

In the quadratic region \(\psi\pm st=(bs\pm t)^2/(2b)\).
In the other region differentiation gives
\[
 \nabla^2(\psi+st)=\frac{1}{1-s}
 \begin{pmatrix}z&1\\1&1/z\end{pmatrix},
 \qquad
 \nabla^2(\psi-st)=\frac{1}{1-s}
 \begin{pmatrix}z&2s-1\\2s-1&1/z\end{pmatrix}.
\]
Both matrices are positive semidefinite because \(|2s-1|\le1\).
At \(z=b\), the values agree and the gradient of \(F\) is \((b,1)\)
on both sides. The normal derivatives of \(\psi\) vanish on the axes,
and reflecting either coordinate interchanges the signs of \(uv\).
Thus the first derivatives match on all interior interfaces.
Continuity at the vertices follows from \(b\le z\le1\) in the outer
region. Restricting to line segments proves convexity on the closed
diamond.

\subsection{The choice of parameter}

\begin{figure}[!ht]
\centering
\begin{tikzpicture}[x=18cm,y=6.4cm,font=\small]
 \foreach \y in {.2,.4,.6}{
  \draw[black!14] (0,\y)--(.50,\y);
  \node[anchor=east] at (0,\y) {\(\pgfmathprintnumber{\y}\)};
 }
 \draw[ink,->] (0,0)--(0,.655) node[above] {Bound};
 \draw[ink,->] (0,0)--(.534,0) node[right] {\(p\)};
 \node[below left] at (0,0) {\(0\)};
 \foreach \x in {.1,.2,.3,.4,.5}{
  \draw[ink] (\x,0)--(\x,-.013) node[below] {\(\pgfmathprintnumber{\x}\)};
 }
 \begin{scope}
  \clip (0,0) rectangle (.5,.61);
  \foreach \b in {.08,.32,.72}{
   \draw[tangent,thick] (0,{\b/2})--(.50,{\b/2+.5*ln(1/\b)});
  }
  \draw[link,line width=1.55pt] (0,0) -- plot[domain=.001:.5,samples=170]
     (\x,{\x*(1+ln(1/(2*\x)))});
 \end{scope}
 \foreach \b in {.08,.32,.72}{
  \fill[link] ({\b/2},{\b/2*(1+ln(1/\b))}) circle[radius=2.2pt];
 }
 \node[tangent,above] at (.227,.617) {\(b=0.08\)};
 \node[tangent,above] at (.395,.617) {\(b=0.32\)};
 \node[tangent,above left] at (.118,.435) {\(b=0.72\)};
 \node[link,below] at (.355,.444) {\(\omega(p)\)};
\end{tikzpicture}
\caption{Each choice of \(b\) gives a line tangent to the sharp bound on
importance error at \(p=b/2\). The lower envelope of these lines is \(\omega(p)\).}
\label{fig:tangents}
\end{figure}
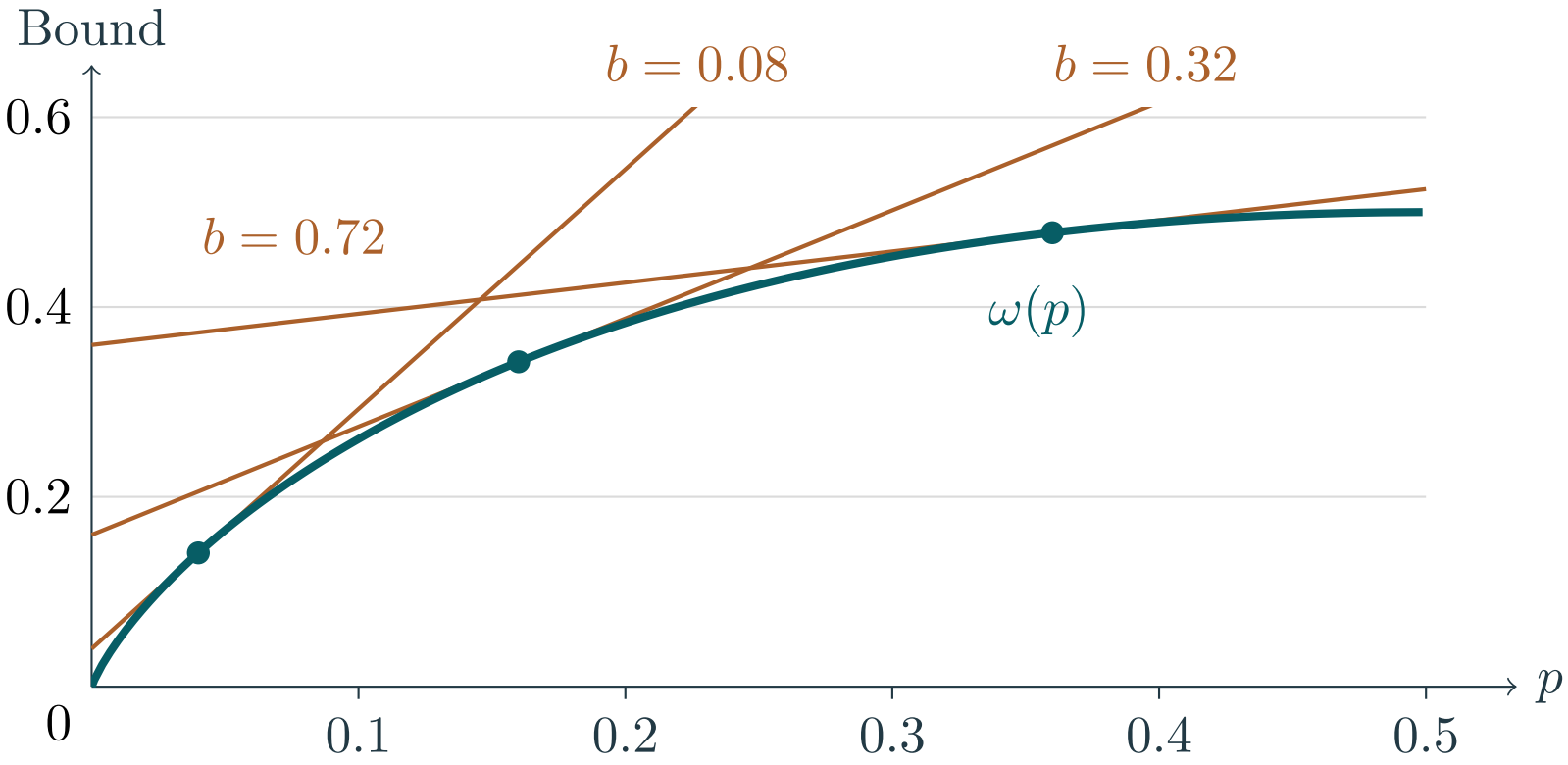

For \(\mu_p\) the cost of the pair given by \(\psi_b\) is
\(b/2+p\ln(1/b)\). For fixed \(b\) this line majorizes
\(\omega\) and agrees with it in value and derivative at \(p=b/2\).
Varying \(b\) gives the entire curve in Figure~\ref{fig:tangents}.

The optimal pair must vary with \(p\). For balanced \(Y,T\), the cost of
any fixed pair is affine in \(p\). Its intercept must be positive, since
\(\omega(p)/p\) tends to infinity as \(p\downarrow0\).

\subsection{The connection with a martingale inequality}

Corollary 2.1 of \BO~\cite{BO} concerns a martingale in \([0,1]\)
and a differentially subordinate martingale. The residual \(Y-T\)
can have either sign. Replacing it by \(\mathbf 1\{Y\ne T\}\) changes
its conditional means. The link can instead be made through the function
\(U^\lambda\) in their proof~\cite[Section 2, pp.~7--8]{BO}.

For \(\lambda=(1+\ln(1/b))/2\), partial convex conjugation gives
\[
 \psi_b(u,v)=\frac b2+
 \sup_{w\in\R}\left\{vw-4U^\lambda
    \left(\frac{1+u}2,\frac w2\right)\right\}.
\]
To check the identity, take \(s=|u|\), \(t=|v|\) and choose \(w\)
with the sign of \(v\). In their piecewise formula the derivative
of the subtracted function with respect to \(|w|\) increases from
zero to \(b(1-s)\), then to \(1-s\), then beyond it. Setting it equal
to \(t\) gives \(|w|=t/b\) in the first region of~\eqref{eq:psi} and
\(|w|=1-s+\ln(t/[b(1-s)])\) in the second. Substitution gives the
two stated values. In particular, if \(B(u,w)\) denotes the term
\(4U^\lambda((1+u)/2,w/2)\), then
\[
 \psi_b(u,v)\pm uv=b/2+\sup_z\{vz-B(u,z\mp u)\}.
\]
The diagonal concavity in~\cite[Lemma 2.2 and (2.5)]{BO} makes each
function inside the supremum convex in \((u,v)\). Thus their result
also gives the convexity needed in the proof of Theorem~\ref{thm:sum}.

\section{Sharpness of the stability bound}\label{app:proof}

\subsection{A fixed order}\label{app:tree}

We adapt the successive two-step transitions in the sharpness
argument of \BO~\cite[Section 2, pp.~9--11]{BO} to a finite tree of
conditional means of
\(Z=(Y+T-1,Y-T)\). Each parent is the probability-weighted average of
its children. The features give the successive branch choices, with
a fixed symbol once a path stops. Each leaf is a vertex of the diamond
and specifies \(Y\) and \(T\). Thus the conditional mean given the first
\(i\) features is exactly the node at depth \(i\).

The product \(uv\) vanishes on both axes. We will repeatedly move off
the axes and back, so that each excursion contributes twice its height
to the total variation of \(H\).

\topic{The first two observations.}
Take \(0<p\le1/2\) and \(b=2p\). From the origin move to
\((\sigma/2,\sigma b/2)\) for a uniform sign \(\sigma\), then with equal
probabilities to \((\sigma,0)\) or \((0,\sigma b)\).
Stop at horizontal vertices. The expected product goes from zero to
\(b/4\) and back to zero, contributing \(p\). If \(b=1\) we are done.

\topic{A repeated pair of observations.}
For \(b<1\), fix \(N\ge1\) and \(q=b^{1/N}\). At round \(j=1,\ldots,N\)
put \(t=b/q^j\). Each continuing path starts at \((0,\sigma qt)\).
The first observation chooses a child according to
\[
 \begin{array}{c|ccc}
 \text{Child} &(-\sigma,0)&(0,\sigma t)&(\sigma(1-q),\sigma qt)\\
 \hline
 \text{Probability}&(1-q)/2&q/2&1/2
 \end{array}
\]
The second observation splits only the last child, sending it to
\((\sigma,0)\) with probability \(1-q\) and \((0,\sigma t)\) with
probability \(q\). These averages give the stipulated parents. In each
round a fraction \(q\) continues on the vertical axis.

The probability of reaching this round is \(q^{j-1}/2=p/(qt)\).
Only the last child has nonzero product. The expected product therefore
rises to \(p(1-q)/2\) and returns to zero. At the end the vertical
vertices have probability \(q^N/2=p\), exactly the prediction error.
Sign symmetry balances \(Y\) and \(T\). With \(2+2N\) features we get
\begin{equation}\label{eq:tree}
 p\big[1+N(1-b^{1/N})\big]\ \longrightarrow\
 p\big[1+\ln(1/b)\big]=\omega(p).
\end{equation}
For \(p=0\) take \(Y=T\) with \(\PP(Y=1)=1/2\).

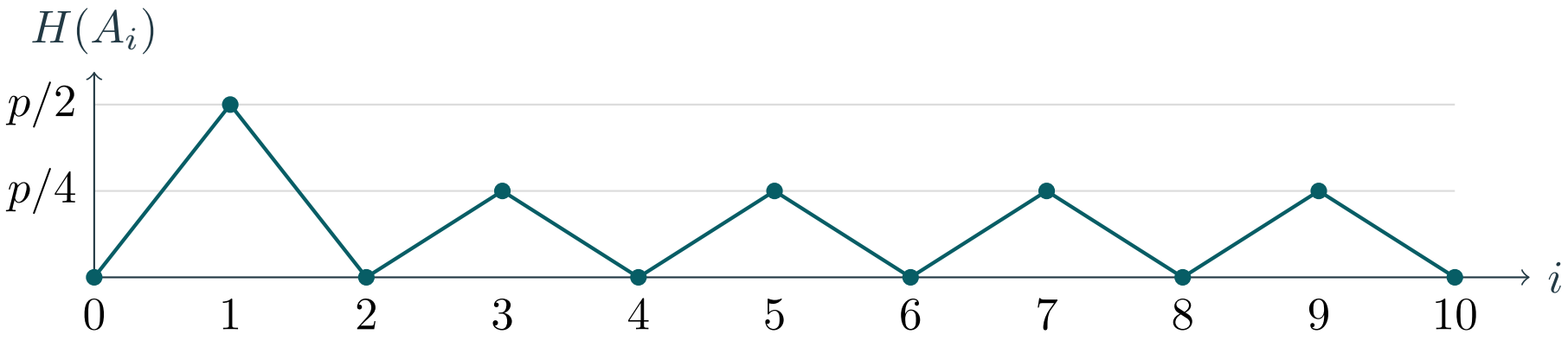
\begin{center}
\begin{tikzpicture}[x=1.04cm,y=.66cm,font=\small]
 \foreach \y/\tick in {1/{p/4},2/{p/2}}{
   \draw[black!14] (0,\y)--(10,\y);
   \node[left] at (0,\y) {\(\tick\)};
 }
 \draw[ink,->] (0,0)--(10.55,0) node[right] {\(i\)};
 \draw[ink,->] (0,0)--(0,2.38) node[above] {\(H(A_i)\)};
 \foreach \x in {0,...,10} \node[below] at (\x,-.06) {\(\x\)};
 \draw[link,thick] plot[mark=*,mark size=1.4pt] coordinates{
  (0,0) (1,2) (2,0) (3,1) (4,0) (5,1) (6,0) (7,1) (8,0) (9,1) (10,0)};
\end{tikzpicture}

\small With \(N=4\) and \(q=1/2\), we have \(p=1/32\).
The total variation is \(p+4(p/2)=3p\).
\end{center}

\subsection{Independent features for a fixed order}

A fresh independent uniform draw on \([0,1]\) can make each successive
branch choice by partitioning the interval into pieces of the prescribed
probabilities at the current node. Given the earlier draws, the future
law depends only on the current node. The same conditional means and
the same importance error are therefore possible with independent features.

\subsection{Preserving the importance error when averaging over orders}\label{app:blocks}

The norm in~\eqref{eq:average} is taken \emph{after} averaging. To keep
the contributions from cancelling, we will make a uniform random order
reveal the same information as the original order with high probability.

Start from any finite sequence \(W_1,\ldots,W_t\) of finite-valued
observations that determines \(Y\) and \(T\). Represent their values in one
finite cyclic group. For an integer \(K\ge2\), replace \(W_j\) by a block
of \(K^{j-1}\) features. Conditional on the original sequence, draw
the blocks independently, each uniformly among tuples summing to
\(W_j\) in the group. One can draw all but any one entry independently
and uniformly, then use the remaining entry to enforce the sum. Thus
every proper subset has a distribution independent of \(W_1,\ldots,W_t\).
The conditional law of the visible entries therefore depends only on
the sums of completed blocks, which we can read from those entries.
Only the last entry of a block can change the optimal squared risk.

Block \(j+1\) finishes before block \(j\) with probability \(1/(1+K)\),
by symmetry of the last entry in their union. Hence the probability
of any change in the completion order is at most \((t-1)/(1+K)\).
Let \(J_j(Q)\) be the sum of the Shapley values in block \(j\) for
response \(Q\). For any order, the total gain from the block is the
contribution of \(W_j\) in the order in which the blocks finish.
Thus \(J(Q)\) is the average contribution vector in completion order.

Write \(I^{\rm ord}(Q)\) for the original vector. Every contribution
vector has nonnegative entries summing to at most \(1/4\). Two such
vectors differ by at most \(1/2\) in \(\ell_1\) and coincide if the
orders agree. It follows that
\[
 \|J(Q)-I^{\rm ord}(Q)\|_1\le \frac{t-1}{2(1+K)} .
\]
Summing within blocks can only decrease the \(\ell_1\) distance.
Consequently the Shapley vectors for the enlarged collection satisfy
\[
 \|I^\sha(Y)-I^\sha(T)\|_1
 \ge \|J(Y)-J(T)\|_1
 \ge \|I^{\rm ord}(Y)-I^{\rm ord}(T)\|_1-\frac{t-1}{1+K}.
\]
The right side tends to the importance error in the original order as \(K\to\infty\).
This proves the claim for finite-valued observations.

For independent uniform \(W_j\), use independent uniform features
on \([0,1]\) and define \(W_j\) as the sum of its block modulo one.
Again any incomplete block reveals nothing about its sum. Applying
this argument to the tree above, first let \(K\) and then \(N\) tend
to infinity. Each construction preserves the joint law of \(Y\)
and \(T\), proving the sharpness assertion of Theorem~\ref{thm:sum}.

\section{Proof of the DC identity}\label{app:duality}

The proof uses the martingale criterion of Kalton, Konyagin and
Vesel\'y~\cite[Lemma~2.4]{KKV} as a guide. As in Beiglb\"ock and
Nutz~\cite[Theorem~3.3]{BN}, we consider the best value obtainable
from each initial state. Here the initial law is fixed.

The Jensen gaps in Theorem~\ref{thm:dc} are well defined. A finite
convex function on \(K\) is continuous on the relative interior of
each face, hence measurable. The vertex values bound it above and
a supporting affine function at a relative interior point bounds it
below.

We prove the reverse inequality in~\eqref{eq:dc} for a fixed order.
Appendix~\ref{app:blocks} then gives the same supremum for the average.
Distinct confusion matrices can have the same mean of \(Z\), so at
each step we keep track of the conditional probabilities of all four
outcomes.

Write the support points as \(z_i\), with positive masses \(a_i\).
For a probability vector \(q\), put \(Bq=\sum_i q_i z_i\) and
\(F(q)=f(Bq)\). A finite observation splits \(q\) into posterior
vectors \(q_j\) with probabilities \(\lambda_j\) such that
\(\sum_j\lambda_jq_j=q\). Every such split is possible by giving
outcome \(j\) and state \(i\) joint mass \(\lambda_j(q_j)_i\).

Let \(Q_t\) be the posterior after \(t\) observations. Let \(V(q)\) be
the supremum of \(\sum_t|\E F(Q_t)-\E F(Q_{t-1})|\) over finite trees
from \(Q_0=q\) to fully revealed states. Reading the branch choices as
features gives \(M_t=BQ_t\). By~\eqref{eq:variation}, \(V(a)\) is a supremum of
importance errors, finite by~\eqref{eq:cost}. After an initial split we can
run nearly optimal continuations one branch at a time, keeping all
other branches fixed. Each step then contributes the absolute change
on that branch times its probability. Hence
\[
 V(q)\ge \sum_j\lambda_j V(q_j)
       +\left|\sum_j\lambda_j F(q_j)-F(q)\right|.
\]
Dropping the absolute value with either sign shows that \(V+F\)
and \(V-F\) are concave on the simplex. Their average \(V\) is concave
as well. We now turn these two concavity inequalities into a single
DC decomposition on \(K\).

Since \(a\) lies in the
relative interior of the simplex, there is an affine function
\(\ell\ge V\) with \(\ell(a)=V(a)\). Put
\[
 \psi(z)=\inf_{Bq=z}\{\ell(q)-V(q)\},\qquad z\in K.
\]
For each sign, \(\psi(z)\pm f(z)\) is the infimum of the convex
function \(\ell-V\pm F\) over \(Bq=z\). Mixtures of feasible
probability vectors are feasible for the corresponding mixtures
of means, so these two functions of \(z\) are convex. Also \(\psi\ge0\), \(\psi(Ba)=0\), and
\(\psi(z_i)=\ell(e_i)\).
Indeed, \(z_i\) is a vertex, so \(Bq=z_i\) requires \(q=e_i\) and
\(V(e_i)=0\).
For the pair \(g_\pm=(\psi\pm f)/2\) we therefore have
\[
 J_\mu(g_+)+J_\mu(g_-)
 =\sum_i a_i\psi(z_i)-\psi(Ba)
 =\sum_i a_i\ell(e_i)=\ell(a)=V(a).
\]
Since these finite trees are admissible feature laws, \(V(a)\le W(\mu)\).
The upper bound proved in Theorem~\ref{thm:dc} gives the reverse
inequality, proving both equality and attainment of the minimum.

\section{Lower bounds with a prescribed number of features}\label{app:dim}

Figure~\ref{fig:sensors} illustrates the gap in Section~\ref{sec:two}
using two channels that never fire together. One rule predicts \(1\)
if \(+\) fires, the other if \(-\) stays silent. The rules disagree only
when both channels are silent.

Each example has one active channel,
\(+\) or \(-\), chosen with equal probability. Events on that channel
follow a Poisson process of rate \(\lambda=\ln(1/p)\) on \([0,1]\).
The other channel is silent. Divide the time interval into \(m\) equal
parts and take one binary reading per channel in each part, giving
\(d=2m\) features. On the active channel the counts are independent,
each with probability \(q=e^{-\lambda/m}=p^{1/m}\) of being zero.
Write \(\sigma_i\in\{+1,-1\}\) for the channel of sensor \(i\).
Let \(X_i\) indicate a positive count and put
\[
 F=\sum_i\sigma_i X_i,\qquad
 Y=\mathbf 1\{F\ge0\},\qquad T=\mathbf 1\{F>0\}.
\]
The probability of complete silence is \(q^m=p\).

\begingroup
\setlength{\intextsep}{6pt}
\setlength{\abovecaptionskip}{5pt}
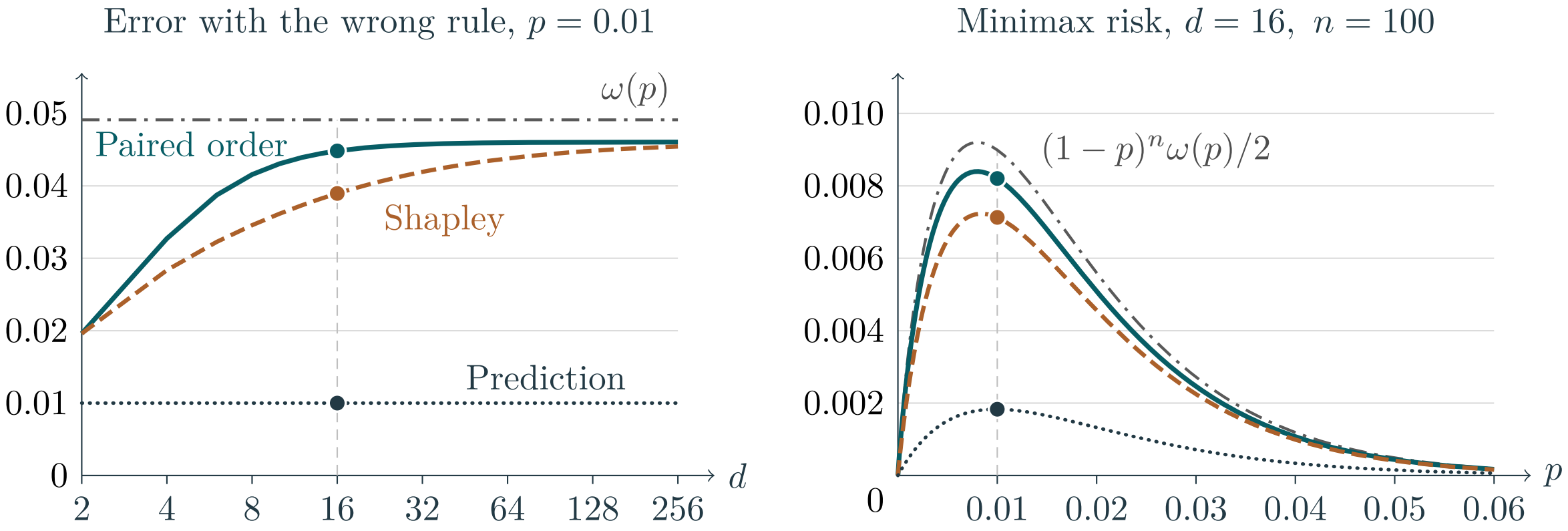
\begin{figure}[!ht]
\centering
\begin{tikzpicture}[font=\small,
  title/.style={ink,anchor=base,inner sep=0pt},
  alt/.style={link,line width=1.35pt},
  shapley/.style={tangent,line width=1.2pt,dash pattern=on 4.3pt off 2pt},
  pred/.style={ink,line width=1pt,line cap=round,dash pattern=on .2pt off 2pt},
  bound/.style={black!65,thick,dash pattern=on 5pt off 2.2pt on 1pt off 2.2pt}]
 \colorlet{sensorAlt}{link}
 \colorlet{sensorSh}{tangent}
 \colorlet{sensorPred}{ink}
 \begin{scope}[x=24pt,y=20.4pt]
  \foreach \y in {2,3,4} \draw[black!14] (1,\y)--(8,\y);
  \foreach \y in {1,...,5} \node[left] at (1,\y) {\(0.0\y\)};
  \draw[ink,->] (1,0)--(1,5.56);
  \node[title] at (4.5,6.12) {Error with the wrong rule, \(p=0.01\)};
  \draw[ink,->] (1,0)--(8.43,0) node[right] {\(d\)};
  \node[left] at (1,0) {\(0\)};
  \foreach \i in {1,...,8}{
   \pgfmathtruncatemacro{\dimtick}{2^\i}
   \draw[ink] (\i,0)--++(0,-2.4pt) node[below] {\(\dimtick\)};
  }
  \draw[black!25,densely dashed] (4,0)--(4,4.91);
  \draw[bound] (1,4.91202)--(8,4.91202);
  \draw[alt] plot coordinates {
    (1,1.9604) (2,3.27273) (2.58496,3.87294) (3,4.15595) (3.32193,4.30506)
    (3.58496,4.39166) (3.80735,4.44596) (4,4.48208) (4.32193,4.52547) (4.58496,4.54947)
    (4.90689,4.56934) (5.24793,4.58276) (5.70044,4.59317) (6.24793,4.59954) (8,4.60467)};
  \draw[shapley] plot coordinates {
    (1,1.9604) (2,2.83528) (2.58496,3.22605) (3,3.4566) (3.32193,3.61462)
    (3.58496,3.73154) (3.80735,3.82227) (4,3.89506) (4.16993,3.95493) (4.45943,4.04791)
    (4.80735,4.14539) (5,4.19309) (5.24793,4.24835) (5.52356,4.30225) (5.75489,4.34188)
    (6.24793,4.41136) (6.78136,4.46737) (7.35755,4.51066) (8,4.54359)};
  \draw[pred] (1,1)--(8,1);
  \draw[draw=white,fill=sensorAlt,line width=.65pt] (4,4.48208) circle[radius=2.4pt];
  \draw[draw=white,fill=sensorSh,line width=.65pt] (4,3.89506) circle[radius=2.4pt];
  \draw[draw=white,fill=sensorPred,line width=.65pt] (4,1) circle[radius=2.4pt];
  \node[black!70,anchor=south east,inner sep=2pt] at (8,4.97) {\(\omega(p)\)};
  \node[link] at (2.29,4.58) {Paired order};
  \node[tangent] at (5.26,3.52) {Shapley};
  \node[ink,above] at (6.45,1) {Prediction};
 \end{scope}
 \begin{scope}[xshift=254pt,x=28pt,y=10.2pt]
  \foreach \y/\val in {2/0.002,4/0.004,6/0.006,8/0.008,10/0.010}{
   \draw[black!14] (0,\y)--(6,\y);
   \node[left] at (0,\y) {\(\val\)};
  }
  \draw[ink,->] (0,0)--(0,11.12);
  \node[title] at (3,12.24) {Minimax risk, \(d=16,\ n=100\)};
  \draw[ink,->] (0,0)--(6.37,0) node[right] {\(p\)};
  \node[below left] at (0,0) {\(0\)};
  \foreach \i in {1,...,6}
   \draw[ink] (\i,0)--++(0,-2.4pt) node[below] {\(0.0\i\)};
  \draw[black!25,densely dashed] (1,0)--(1,9);
  \draw[bound] plot coordinates {
    (0,0) (0.01,0.47112) (0.02,0.86493) (0.03,1.22546) (0.04,1.5624)
    (0.05,1.8805) (0.06,2.18262) (0.07,2.47074) (0.08,2.74628) (0.09,3.01035)
    (0.11,3.50753) (0.13,3.96774) (0.14,4.18528) (0.16,4.59731) (0.18,4.98086)
    (0.19,5.1627) (0.21,5.50776) (0.23,5.8295) (0.26,6.27179) (0.29,6.66972)
    (0.32,7.02721) (0.35,7.34766) (0.38,7.63406) (0.41,7.88908) (0.44,8.1151)
    (0.47,8.31429) (0.49,8.43315) (0.51,8.54152) (0.54,8.68548) (0.58,8.84521)
    (0.61,8.94274) (0.65,9.04565) (0.69,9.12021) (0.73,9.16907) (0.77,9.19464)
    (0.81,9.19913) (0.85,9.18454) (0.9,9.1423) (0.95,9.0764) (1,8.9898)
    (1.07,8.83876) (1.14,8.65872) (1.22,8.42452) (1.31,8.13319) (1.38,7.89143)
    (1.47,7.56699) (1.85,6.14216) (2.04,5.45295) (2.14,5.10599) (2.24,4.77209)
    (2.34,4.4523) (2.43,4.17714) (2.54,3.85755) (2.64,3.58314) (2.74,3.32402)
    (2.85,3.05641) (2.95,2.82859) (3.06,2.59445) (3.17,2.37691) (3.28,2.17522)
    (3.41,1.95621) (3.54,1.75688) (3.68,1.56266) (3.82,1.38802) (3.96,1.2313)
    (4.11,1.08153) (4.26,0.94873) (4.42,0.82389) (4.59,0.70816) (4.76,0.60784)
    (4.94,0.51632) (5.13,0.43395) (5.33,0.36083) (5.54,0.29678) (5.76,0.24141)
    (6,0.19235)};
  \draw[alt] plot coordinates {
    (0,0) (0.01,0.41146) (0.02,0.76401) (0.03,1.08905) (0.04,1.39405)
    (0.05,1.6828) (0.06,1.95762) (0.07,2.22011) (0.09,2.71263) (0.11,3.16723)
    (0.13,3.5886) (0.14,3.78794) (0.16,4.16574) (0.18,4.51768) (0.19,4.6846)
    (0.21,5.00149) (0.23,5.29708) (0.26,5.70359) (0.29,6.06948) (0.32,6.39828)
    (0.35,6.69308) (0.38,6.95659) (0.41,7.19125) (0.44,7.39923) (0.47,7.58252)
    (0.51,7.79161) (0.54,7.92406) (0.58,8.071) (0.61,8.1607) (0.65,8.25531)
    (0.69,8.32382) (0.73,8.36866) (0.77,8.39207) (0.81,8.39607) (0.85,8.38252)
    (0.9,8.34349) (0.95,8.28272) (1,8.20293) (1.07,8.06387) (1.14,7.89819)
    (1.22,7.68279) (1.31,7.41499) (1.38,7.19287) (1.47,6.89491) (1.85,5.58816)
    (2.04,4.95707) (2.14,4.63962) (2.24,4.33428) (2.34,4.04201) (2.43,3.79066)
    (2.54,3.49888) (2.64,3.24849) (2.74,3.01218) (2.85,2.76826) (2.95,2.56072)
    (3.06,2.34755) (3.17,2.1496) (3.28,1.96619) (3.41,1.76714) (3.54,1.58611)
    (3.68,1.40984) (3.82,1.25145) (3.96,1.10943) (4.11,0.97379) (4.26,0.85362)
    (4.42,0.74073) (4.59,0.63618) (4.76,0.54562) (4.94,0.46308) (5.13,0.38886)
    (5.33,0.32303) (5.54,0.26543) (6,0.17167)};
  \draw[shapley] plot coordinates {
    (0,0) (0.01,0.29344) (0.02,0.55942) (0.03,0.81037) (0.05,1.27876)
    (0.07,1.71123) (0.09,2.1136) (0.1,2.30468) (0.12,2.66837) (0.14,3.00924)
    (0.17,3.48163) (0.19,3.7727) (0.22,4.17652) (0.25,4.54402) (0.28,4.87815)
    (0.31,5.18149) (0.34,5.45631) (0.37,5.70468) (0.4,5.92843) (0.43,6.12927)
    (0.46,6.30874) (0.49,6.46828) (0.53,6.65226) (0.56,6.77027) (0.6,6.9031)
    (0.63,6.98568) (0.67,7.07486) (0.7,7.12721) (0.74,7.17917) (0.78,7.2124)
    (0.82,7.22856) (0.86,7.2292) (0.91,7.21029) (0.95,7.18099) (1,7.12859)
    (1.08,7.0132) (1.16,6.86556) (1.25,6.66906) (1.34,6.44793) (1.42,6.23608)
    (1.52,5.95718) (1.92,4.79082) (2.11,4.25515) (2.31,3.72588) (2.41,3.47718)
    (2.51,3.23992) (2.61,3.0144) (2.71,2.80074) (2.81,2.59891) (2.91,2.40875)
    (3.01,2.23001) (3.12,2.0462) (3.22,1.89032) (3.33,1.73068) (3.46,1.55718)
    (3.59,1.39914) (3.72,1.25552) (3.86,1.11577) (4,0.99027) (4.15,0.87022)
    (4.3,0.76369) (4.46,0.66347) (4.62,0.57562) (4.79,0.49429) (4.97,0.42003)
    (5.15,0.35641) (5.55,0.24623) (6,0.16125)};
  \draw[pred] plot coordinates {
    (0,0) (0.05,0.2378) (0.1,0.4524) (0.15,0.64546) (0.2,0.81857)
    (0.25,0.9732) (0.31,1.1363) (0.37,1.27698) (0.43,1.3973) (0.49,1.49913)
    (0.56,1.59687) (0.62,1.66441) (0.69,1.7263) (0.76,1.77198) (0.84,1.80676)
    (0.92,1.8254) (1,1.83016) (1.09,1.82145) (1.19,1.79724) (1.3,1.75642)
    (1.42,1.69879) (1.65,1.56275) (2.34,1.09612) (2.72,0.86277) (2.94,0.74361)
    (3.15,0.64157) (3.36,0.55081) (3.58,0.46727) (3.83,0.38559) (4.08,0.31663)
    (4.35,0.25466) (4.64,0.2005) (5.26,0.11838) (6,0.06165)};
  \draw[draw=white,fill=sensorAlt,line width=.65pt] (1,8.20293) circle[radius=2.4pt];
  \draw[draw=white,fill=sensorSh,line width=.65pt] (1,7.12859) circle[radius=2.4pt];
  \draw[draw=white,fill=sensorPred,line width=.65pt] (1,1.83016) circle[radius=2.4pt];
  \node[black!70,anchor=west] at (1.3,8.98) {\((1-p)^n\omega(p)/2\)};
 \end{scope}
\end{tikzpicture}
\caption{The dots mark \(d=16\) and \(p=0.01\). For the wrong rule (left),
the importance error in paired order (alternating \(+\) and \(-\) readings)
is about \(4.5\) times the prediction error. The same ratio holds for the
minimax risks after \(100\) labels (right).}
\label{fig:sensors}
\end{figure}
\endgroup

Suppose \(S\) contains \(a\) positive and \(b\) negative sensors.
Given silence on \(S\), the two channels have posterior probabilities
proportional to \(q^a\) and \(q^b\). The active channel's sign equals
\(Y+T-1\) except on complete silence, where both have mean zero.
Since \(Y-T\) indicates this event,~\eqref{eq:product} gives
\[
 H(S)=p\,\E[Y+T-1\mid X_S=0]
     =p\,\frac{q^a-q^b}{q^a+q^b}
     =-p\tanh\!\left(\frac{\lambda}{d}(a-b)\right),
 \qquad \lambda\asymp L_p .
\]

\topic{A fixed order.}
Assign the two readings of each successive interval to consecutive
positions in the given order, \(+\) first.
The imbalance \(a-b\) alternates between zero and one, so~\eqref{eq:variation} gives
\[
 \|I^\ord(Y)-I^\ord(T)\|_1
 =pd\tanh(\lambda/d)\asymp p\min\{d,L_p\}.
\]
Reading all positive sensors first takes the imbalance from zero to
\(m\) and back, giving only \(2p\tanh(\lambda/2)\) for every \(m\).

\topic{A uniform order.}
With the arrival times in~\eqref{eq:arrival}, the imbalance at time \(t\)
is \(D=\sum_i\sigma_i B_i\), with variance \(v=dt(1-t)\).
At \(t=1/2\) its standard deviation is \(\sqrt d/2\), so the argument
of \(\tanh\) now has scale \(\lambda/\sqrt d\).

Adding sensor \(i\) changes \(H\) with sign \(-\sigma_i\) in every order.
Since \(\sum_i\sigma_i=0\), summing~\eqref{eq:arrival} with these signs gives
\[
 \|I^\sha(Y)-I^\sha(T)\|_1
 =-\sum_i\sigma_i\varphi_i(H)
 =p\int_0^1\frac{\E[D\tanh(\lambda D/d)]}{t(1-t)}\,dt .
\]
Pair each positive sensor with a negative one. Each pair contributes
\(B_i-B_j\) to \(D\), with second and fourth moments \(2t(1-t)\).
Independence across pairs gives
\(\E D^4=v+3(1-2/d)v^2\le dv\).
For \(x\ge0\), integrating \(1-\tanh^2 x\ge 1-x^2\) gives
\(\tanh x\ge x-x^3/3\). To control the cubic term, take
\(s=\min\{\lambda/d,1/\sqrt d\}\). Then \(s^2d\le1\), so
\[
 \E[D\tanh(\lambda D/d)]\ge \E[D\tanh(sD)]
 \ge sv-\tfrac13s^3\E D^4\ge\tfrac23sv .
\]
Integration gives an importance error of at least
\(\tfrac23 psd=\tfrac23 p\min\{\lambda,\sqrt d\}\).
For \(d\ge\lambda^2\) we have \(s=\lambda/d\). Keeping the cubic term
and using \(\tanh x\le x\) for \(x\ge0\) puts \(\|I^\sha(Y)-I^\sha(T)\|_1/p\) in
\([\lambda-\lambda^3/(3d),\lambda]\). Thus both importance errors in the
left panel of Figure~\ref{fig:sensors} tend to \(p\ln(1/p)\). In particular,
averaging over orders can give a larger error than reading one channel
at a time.

\topic{Balancing \(Y\) and \(T\).}
For the later lower bounds, append the same independent fair bit to
every sensor. Complement \(Y\) and \(T\) when the bit is one. Both
are now balanced. Every nonempty set \(S\) reveals the bit, so
\(R_Y(S)\) and \(R_T(S)\) are unchanged. Also \(H(\varnothing)=0\)
before and after the change.
For odd \(d\ge3\), add a constant feature to the construction for \(d-1\).
For \(d=1\), take \(X_1=Y\sim\mathrm{Bernoulli}(p)\) and \(T=0\),
giving importance error \(p(1-p)\).

\section{The worst pair of rules}\label{app:two}

For the convention under consideration let \(W_d(0)=0\).
If \(p>1/2\), complementing \(h_1\) preserves the distance between
the contribution vectors and makes the sample less likely to
distinguish the rules. By Proposition~\ref{prop:pair},
\begin{equation}\label{eq:maxrisk}
 \Risk_{n,d}(2)=\tfrac12\sup_{0\le p\le1/2}(1-p)^n W_d(p).
\end{equation}
For \(d\) features, taking \(p=1/(2n)\) is optimal up to constants.
Indeed, by Proposition~\ref{prop:dimension},
\[
 \Risk_{n,d}(2)\asymp W_d(1/(2n))\asymp
 \begin{cases}
  \min\{\sqrt d,1+\ln n\}/n &\text{for Shapley values},\\
  \min\{d,1+\ln n\}/n &\text{for a fixed order}.
 \end{cases}
\]
For the lower bound, use \((1-1/(2n))^n\ge1/2\) in~\eqref{eq:maxrisk}.
For the upper bound, \(p(1-p)^n\le1/n\) controls the terms linear in
\(p\) in~\eqref{eq:dim}. For the logarithmic term use monotonicity of
\(\Omega\) when \(p\le1/n\) and \(\ln(1/p)<\ln n\) otherwise.

In unrestricted dimension replace \(W_d\) by \(\omega\) using
Theorem~\ref{thm:sum} and the finite construction in Appendix~\ref{app:blocks}.
Put \(p=z/n\). Multiplying the objective by \(2n/\ln n\) gives
\[
 (1-z/n)^n z\,\frac{1+\ln(n/(2z))}{\ln n}\ \longrightarrow\ ze^{-z}.
\]
The convergence is uniform on compact subsets of \((0,\infty)\), and
\(Cze^{-z}(1+|\ln z|)\) bounds both tails for \(n\ge2\).
The limit is maximized at \(z=1\), giving worst-case importance error
asymptotic to \((\ln n)/(2en)\). For prediction, \(p(1-p)^n/2\) is
maximized at \(p=1/(n+1)\), giving \(1/(2en)\) asymptotically in every
dimension.

\section{The correction}\label{app:prior}

\subsection{What the correction estimates}

Write \(h_A=P_Ah\). For predecessors \(A\) of \(i\), let
\[
 G_i(y,x)=(y-h_A(x))^2-(y-h_{A\cup\{i\}}(x))^2,
\]
averaging over orders for Shapley values. In that case SAGE with
conditional sampling targets \(\E G_i(Y,X)\)~\cite[Algorithm~1 and Theorem~1]{SAGE}.
Also \(\E G_i(T,X)=I_{P,i}(h)\) and
\[
 G_i(Y,X)-G_i(T,X)=2(Y-T)(\Delta_i h)(X).
\]
Thus~\eqref{eq:correct} gives
\(\widehat I_i=\mathbb P_m G_i(Y,X)-[\mathbb P_m G_i(T,X)-I_{P,i}(h)]\).
This is the prediction-powered mean estimator of Angelopoulos et
al.~\cite[Section~1.3]{PPI} with \(\E G_i(T,X)\) known exactly.
Given \(h\), it is unbiased for \(\E G_i(Y,X)\). Its bias for
\(I_{P,i}(h_*)\) is \(-I_{P,i}(h_*-h)\).

For comparison with Paillard et al.~\cite[Theorem~4.10]{Paillard},
under squared loss the excess risk of using the conditional forecast
\(P_Ah\) for \(Y\) is exactly \(\E[(P_A(h_*-h))^2]\).

When \(i\) enters last, \(A\) contains all other features, and
\[
 \E G_i(Y,X)=\E[(Y-h_A)^2]-\E[(Y-h)^2].
\]
This difference is the numerator in the lower bound of Aufiero and
Janson~\cite[Eqs.~(2.1)--(2.3)]{AJ}
for a normalized total sensitivity index. Our identity applies at
every step and controls the sum of the biases over features.

\subsection{The cost of correction in a fixed order}\label{app:variation}

For the fixed-order bound in Proposition~\ref{prop:correction} we need
to control the size of the forecast changes on the inputs where \(h\)
makes a mistake. We first give a bound that applies to either convention.
Condition on \(h\) and write \(S_h(x)=\|\Delta h(x)\|_2^2\).
The correction vector \(C(X)=2\varepsilon(X)\Delta h(X)\) then has
squared length \(4S_h(X)\) on a mistake and zero otherwise.

Since \(\widehat I=I_P(h)+\bar C\), all the sampling error comes from
the average \(\bar C\) of the \(m\) independent corrections. As in the
proof for Shapley values,
\[
 \E\|\bar C-\E_X C\|_2^2
 =\frac{1}{m}\E_X\|C-\E_X C\|_2^2
 \le\frac{4}{m}\E_X[\varepsilon^2 S_h].
\]
Combining the bias bound with Cauchy--Schwarz gives
\begin{equation}\label{eq:both}
 \begin{aligned}
 \E[\|\widehat I-I_P(h_*)\|_1\mid h]
 &\le p+\E\|\bar C-\E_X C\|_1\\
 &\le p+\sqrt{d\,\E\|\bar C-\E_X C\|_2^2}\\
 &\le p+2\sqrt{\frac{d}{m}\E_X[\varepsilon^2 S_h]} .
 \end{aligned}
\end{equation}

For Shapley values we bounded \(S_h\) at each input. In a fixed order
it can be large on some inputs, but an exponential moment bound will
control its average even on a rare set of mistakes.

Number the features in order and write \(M_i=P_{A_i}h\),
\(V_i=M_i(1-M_i)\), \(D_i=(M_i-M_{i-1})^2\). Then \(S_h=\sum_i D_i\).
By total variance, \(\E[V_i+D_i\mid X_{A_{i-1}}]=V_{i-1}\).
Since \(D_i\in[0,1]\) and \(V_i\le1/4\),
\[
 e^{D_i}(1+4V_i)\le(1+2D_i)(1+4V_i)\le 1+4V_i+4D_i .
\]
Multiply by \(\exp(\sum_{j<i}D_j)\), condition on the first \(i-1\)
features and iterate. This gives \(\E e^{S_h}\le1+4V_0\le2\).
Consequently \(\E[e^{S_h}\mid \varepsilon\ne0]\le2/p\) for \(p>0\). By Jensen,
\(\E[S_h\mid \varepsilon\ne0]\le\ln(2/p)\). Together with \(S_h\le d\), this yields
\[
 \E_X[\varepsilon^2 S_h]\le p\min\{d,\ln(e/p)\},
\]
with value zero at \(p=0\). Substituting in~\eqref{eq:both} finishes the proof.

\subsection{Connection with influence functions}

Our correction also has a one-step interpretation. Gnasso~\cite[Theorem~2]{Gnasso}
uses a one-step estimator to construct confidence intervals for
\(I^\sha(h(X))\) when \(h\) is fixed and the input distribution is unknown. Balakrishnan, Kennedy and
Wasserman~\cite{BKW} compare plug-in and one-step estimators of scalar
functionals given the accuracy of a preliminary estimate. To derive
the correction for known \(P_X\), first allow noisy labels.

Let \(\eta=\E[Y\mid X]\) and \(\eta_A=P_A\eta\). By~\eqref{eq:game},
the gain from observing \(X_A\) is \(\E[\eta_A^2]-(\E Y)^2\).
Only the first term depends on \(A\). In the unrestricted regression
model its influence function is
\((2Y-\eta_A)\eta_A-\E[\eta_A^2]\)
by Klein et al.~\cite[Proposition~5.1]{KLNR}. With the input distribution known,
subtract its conditional expectation given \(X\) as in Xu, Witten
and Shojaie~\cite[Theorem~3.1]{XWS}. This leaves \(2(Y-\eta)\eta_A\).
Substituting \(h\) for \(\eta\) gives the one-step estimate
\[
 \E[(P_Ah)^2]+2\mathbb P_m[(Y-h)P_Ah].
\]
Differences across successive sets recover~\eqref{eq:correct}, also
after averaging over orders. In our experiment \(Y=\eta(X)\), so
the influence function at \(\eta\) vanishes. Equation~\eqref{eq:expansion}
and Proposition~\ref{prop:correction} quantify the importance error when
we use \(h\) in place of \(\eta\).

\subsection{When does holding out labels help?}\label{app:devices}

For the two rules in Figure~\ref{fig:sensors}, choosing uniformly among
consistent rules already minimizes both worst-case errors.
Now let each device have its own rule for silence.

Each example comes from one of \(k=128\) devices chosen uniformly.
Independently, we generate 16 readings as in Appendix~\ref{app:dim} with
silence probability \(\rho=0.01\). The device ID is a seventeenth feature.
A signal still determines the label. On silence, device \(j\) gives label
\(\theta_j\in\{0,1\}\). The learner knows the input law and all \(2^k\)
possible rules, but not the fraction \(z=k^{-1}\sum_j\theta_j\) of devices
that give label one on silence.

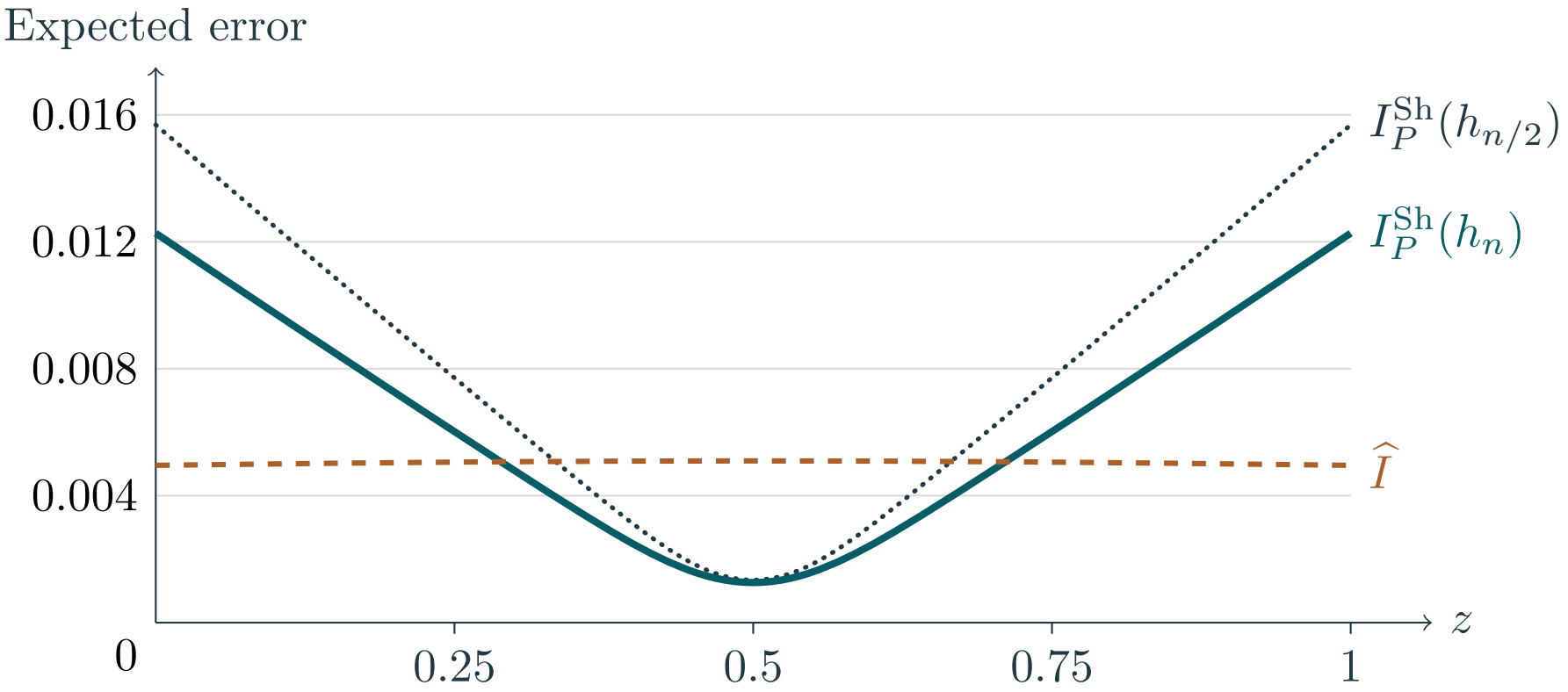
\begin{figure}[!ht]
\centering
\begin{tikzpicture}[x=2.56pt,y=6.8pt,font=\small,
  half/.style={ink,line width=1pt,line cap=round,dash pattern=on .2pt off 2pt},
  full/.style={link,line width=1.55pt},
  corrected/.style={tangent,line width=1.15pt,dashed}]
 \foreach \y/\val in {4/0.004,8/0.008,12/0.012,16/0.016}{
  \draw[black!14] (0,\y)--(100,\y);
  \node[left] at (0,\y) {\(\val\)};
 }
 \draw[ink,->] (0,0)--(0,17.5) node[above] {Expected error};
 \draw[ink,->] (0,0)--(106.8,0) node[right] {\(z\)};
 \node[below left] at (0,0) {\(0\)};
 \foreach \x/\val in {25/0.25,50/0.5,75/0.75,100/1}
  \draw[ink] (\x,0)--++(0,-2.4pt) node[below] {\(\val\)};
  \draw[half] plot coordinates {
    (0,15.68371) (6.25,13.66581) (11.71875,11.91348) (22.65625,8.4462) (28.90625,6.48729)
    (34.375,4.78862) (37.5,3.83341) (39.84375,3.14103) (41.40625,2.70422) (42.96875,2.3011)
    (43.75,2.11698) (44.53125,1.94738) (45.3125,1.79457) (46.09375,1.66078) (46.875,1.54812)
    (47.65625,1.45846) (48.4375,1.39333) (49.21875,1.35385) (50,1.34064) (50.78125,1.35385)
    (51.5625,1.39333) (52.34375,1.45846) (53.125,1.54812) (53.90625,1.66078) (54.6875,1.79457)
    (55.46875,1.94738) (56.25,2.11698) (57.03125,2.3011) (58.59375,2.70422) (60.15625,3.14103)
    (62.5,3.83341) (65.625,4.78862) (71.09375,6.48729) (77.34375,8.4462) (88.28125,11.91348)
    (93.75,13.66581) (100,15.68371)};
  \draw[full] plot coordinates {
    (0,12.27111) (6.25,10.68618) (11.71875,9.31122) (22.65625,6.5945) (28.125,5.25307)
    (32.8125,4.11596) (35.9375,3.37432) (38.28125,2.83976) (39.84375,2.50233) (41.40625,2.18797)
    (42.96875,1.9051) (44.53125,1.66312) (45.3125,1.56047) (46.09375,1.47158) (46.875,1.39747)
    (47.65625,1.33899) (48.4375,1.29682) (49.21875,1.2714) (50,1.26293) (50.78125,1.2714)
    (51.5625,1.29682) (52.34375,1.33899) (53.125,1.39747) (53.90625,1.47158) (54.6875,1.56047)
    (55.46875,1.66312) (57.03125,1.9051) (58.59375,2.18797) (60.15625,2.50233) (61.71875,2.83976)
    (64.0625,3.37432) (67.1875,4.11596) (71.875,5.25307) (77.34375,6.5945) (88.28125,9.31122)
    (93.75,10.68618) (100,12.27111)};
  \draw[corrected] plot coordinates {
    (0,4.95685) (15.625,5.02519) (27.34375,5.06504) (39.0625,5.08961) (50,5.09722)
    (60.9375,5.08961) (72.65625,5.06504) (84.375,5.02519) (100,4.95685)};
 \node[ink,right] at (100,15.684) {\(I_P^\sha(h_{n/2})\)};
 \node[link,right] at (100,12.271) {\(I_P^\sha(h_n)\)};
 \node[tangent,right] at (100,4.957) {\(\widehat I\)};
\end{tikzpicture}
\caption{Expected \(\ell_1\) distance to \(I_P^\sha(h_*)\) as a function of the
fraction \(z\) of devices giving label \(1\) on silence. We average over samples
and random guesses. The estimator \(\widehat I\) in~\eqref{eq:correct} uses half of
the \(n=6400\) labels for training and half for the correction.}
\label{fig:devices}
\end{figure}

A silent example from device \(j\) reveals \(\theta_j\). After \(s\) training
examples, the fitted rule \(h_s\) uses the revealed bits and guesses each
remaining bit by an independent fair coin. Each example reveals a given
bit with probability \(\rho/k\). Thus \(\E p(h_s)=(\rho/2)(1-\rho/k)^s\) for every \(\theta\).
At \(n=6400\), the expected prediction error of \(h_n\) is \(0.00303\)
for every \(z\), yet the expected error in its Shapley values varies
by nearly a factor of ten (Figure~\ref{fig:devices}).

Permuting the device IDs preserves all contributions, so the Shapley vector
depends on \(\theta\) only through \(z\). When all devices agree, every wrong guess shifts the
fitted share \(\hat z\) in the same direction. The held-out labels reveal this
shift on average since \(\E[\mathbb P_m(Y-h(X))\mid h]=\rho(z-\hat z)\).
At the same budget of \(6400\) labels, the correction reduces the largest
expected error over the class from \(0.01227\) to \(0.00510\).
At \(z=1/2\), opposite mistakes tend to cancel, yet the correction still
incurs sampling error. Here it increases the expected error from
\(0.00126\) to \(0.00510\).

\topic{Computing the curves.}
Suppose we observe silence on \(a\) positive and \(b\) negative sensors.
With \(q=\rho^{1/8}\), the forecast given these readings is
\((q^a+(2u-1)\rho)/(q^a+q^b)\), where \(u\) is the rule's label for silence
if the ID is observed and its share of ones otherwise.
Averaging over predecessor sets gives the contributions and corrections in~\eqref{eq:correct}.

Imagine guessing all \(k\) bits before training and replacing each guess
when the data reveal the bit. The number \(w\) of wrong guesses initially
has law \(\mathrm{Bin}(k,1/2)\) and decreases by one with probability
\(\rho w/k\) per training example. Given \(w\), the wrong devices form a uniform
subset. If \(v\) of these have \(\theta_j=1\), then \(\hat z=z+(w-2v)/k\).
Each held-out residual is \(+1\) or \(-1\) with probabilities \(\rho v/k\) and
\(\rho(w-v)/k\), respectively, and zero otherwise. We sum the loss over these
count distributions.

\section{Lower bounds for the minimax theorem}\label{app:learning}

We prove the two terms in~\eqref{eq:minimax} separately. Their maximum
is at least half their sum. In each experiment \(P_X\) and all candidate
rules are known. For either task, the expected error averaged over a
prior on the true rule is a lower bound on the worst-case expected error.

For a response \(Q\), write \(v_Q(A)=\Var(\E[Q\mid X_A])\) for the
gain in~\eqref{eq:game}. For a rule \(h\), write \(v_h(A)\) for \(v_{h(X)}(A)\).

\subsection{A lower bound with just two features}

We will hide which of two features predicts the label on a small part
of the population. Even a labeled example from this part need not tell
us which feature matters. An unknown binary function shared by all
examples can mask this information.

Set \(b=k/(8n)\). Let \(B\) be Bernoulli with mean \(b\), let \(Z\)
be uniform on \(\{0,1\}^{k-1}\), and let \(D,C_1,C_2\) be fair bits,
all independent. Put \(X_i=(B,Z,D,C_i)\) for \(i=1,2\), padding with
constants if needed. The \(2^k\le M\) rules are indexed by
\(i\in\{1,2\}\) and \(\theta\in\{0,1\}^{k-1}\). They give labels
\[
 Y_{i,\theta}=
 \begin{cases}
 D & B=0,\\
 C_i+\theta\cdot Z\pmod 2 & B=1.
 \end{cases}
\]
Every rule is balanced. Either feature reveals \(B,Z,D\). On \(B=1\)
we know the label if we see \(C_i\), and otherwise it remains a fair
bit. Hence for nonempty \(A\subseteq\{1,2\}\),
\[
 v_{Y_{i,\theta}}(A)=\frac{1-b}{4}+\frac b4\,\mathbf 1_{\{i\in A\}}.
\]
Only the second term depends on \(i\), and either convention allocates
it entirely to feature \(i\). The two contribution vectors are \(b/2\) apart in \(\ell_1\).

Choose \(i,\theta\) uniformly and independently. Conditional on the
inputs, take the \(m\) rows with \(B=1\) and form the binary matrix with
rows \(Z\). When it has full row rank over \(\mathbb F_2\), its product
with \(\theta\) is uniform on \(\{0,1\}^m\). The labels have the same
law for both choices of \(i\), so the conditional expected importance
error is at least \(b/4\).

Given \(m\), any specified nonempty sum of rows vanishes with probability
\(2^{1-k}\). Thus the probability of deficient rank is at most
\[
 \min\{1,(2^m-1)2^{1-k}\}\le 2m/k .
\]
For \(m\le k\) use the chord bound \(2^m-1\le (m/k)(2^k-1)\).
For \(m>k\) the inequality is immediate. This also covers \(k=1\),
when \(Z\) has length zero. Since \(\E m=nb=k/8\), the full rank
event has probability at least \(3/4\). This gives expected importance
error at least \(3b/16\).

\topic{The cost of prediction.}
The union bound in Section~\ref{sec:many} gives expected prediction error
\(O(k/n)\). For a matching lower bound let a uniform index
\(J\in\{1,\ldots,k\}\) select a hidden fair bit \(\theta_J\) on an
independent event of probability \(k/(2n)\), and let the label be zero
otherwise. Make \(J\) and the event visible in the input. Each bit
remains unseen with probability \((1-1/(2n))^n\ge1/2\), giving average
prediction error at least \(k/(8n)\).

\subsection{Combining several binary choices}\label{app:grouped}

Fix \(2\le t\le d\). Take a balanced pair \(h_0,h_1\) on \(t\)
features from Appendix~\ref{app:dim} that disagree with probability
\(p=k/(2n)\). Write \(I_0,I_1\) for their contribution vectors and
\(D=\|I_1-I_0\|_1\).
We have room for \(s=\min\{k,\lfloor d/t\rfloor\}\) blocks, each
with \(t\) coordinates. Divide \(k\) indices into \(s\) groups as
evenly as possible. Let \(b(j)\) be the group containing \(j\) and
let \(m_b\) be the size of group \(b\).

Generate independent copies \(W_b\) of the input of the pair and an
independent uniform index \(J\in\{1,\ldots,k\}\). Coordinate \(i\)
in block \(b\) is \((J,W_{b,i})\). Fill spare positions with constants.
For \(\theta\in\{0,1\}^k\) set
\[
 Y_\theta=h_{\theta_J}(W_{b(J)}).
\]
This gives \(2^k\) balanced rules. If \(A_b\) denotes the part of \(A\)
in block \(b\), then
\[
 v_{Y_\theta}(A)=\frac1k\sum_{j=1}^k v_{h_{\theta_j}}(A_{b(j)}).
\]
Indeed, observing any active coordinate reveals \(J\), the mean given
\(J\) is always \(1/2\), and other blocks give no further information.
With only constant coordinates both sides vanish. For a fixed order
keep the original sequence inside each block. A uniform order induces
a uniform order there. By linearity, the contributions in block \(b\) are
\[
 \frac{m_b I_0+N_b(I_1-I_0)}{k},\qquad
 N_b=\sum_{j:\,b(j)=b}\theta_j .
\]

\topic{The cost of estimating a count.}
Give the bits independent fair priors. An example reveals bit \(j\)
precisely when \(J=j\) and the rules disagree in its block, with
probability \(p/k=1/(2n)\). Given the sample, all unrevealed bits
remain independent and fair. If \(U_b\) such bits are in block \(b\),
the unknown part of \(N_b\) has law \(\mathrm{Bin}(U_b,1/2)\).

For \(C\sim\mathrm{Bin}(u,1/2)\) a median is \(u/2\), and
\begin{equation}\label{eq:count}
 \inf_z\E|C-z|=\E|C-u/2|\ge\sqrt u/(2\sqrt3).
\end{equation}
Indeed, \(Z=2C-u\) is a sum of independent fair signs. For \(u>0\),
\(\E Z^2=u,\ \E Z^4=3u^2-2u\), so H\"older gives
\(\E|Z|\ge(\E Z^2)^{3/2}/(\E Z^4)^{1/2}\).
Each contribution in block \(b\) is affine in \(N_b\).
Applying~\eqref{eq:count} to each gives conditional expected importance
error at least \(D\sqrt{U_b}/(2\sqrt3\,k)\) on that block.
Since \(\E U_b=m_b(1-p/k)^n\ge m_b/2\), we have
\(\E\sqrt{U_b}\ge\E U_b/\sqrt{m_b}\ge\sqrt{m_b}/2\).
Summing and using \(m_b\ge k/(2s)\) gives
\begin{equation}\label{eq:blocks}
 \Risk_{n,d}(M)\gtrsim \frac{D}{k}\sum_{b=1}^s\sqrt{m_b}
 \gtrsim D\sqrt{s/k}.
\end{equation}

\subsection{Choosing the block size}\label{app:size}

A larger block makes one binary choice more costly. A smaller block
lets us record more choices separately. We use just enough coordinates
to reach the logarithmic factor, or all \(d\) if there are too few.
Recall \(p=k/(2n)\), so \(1+\ln(1/(2p))=L\).

\topic{Shapley values.}
Take \(t=\min\{d,\max\{2,\lceil L^2\rceil\}\}\). The pair in
Appendix~\ref{app:dim} gives \(D\gtrsim p\min\{\sqrt t,L\}\).
If \(d\le L^2\), we have one block and~\eqref{eq:blocks} yields
\(p\sqrt{d/k}=\sqrt{dk}/(2n)\), up to a constant.
If \(d>L^2\), then \(t\asymp L^2\) and
\(s\asymp\min\{k,d/L^2\}\). By~\eqref{eq:blocks} the minimax importance error is at least a constant times
\[
 pL\min\{1,\sqrt{d/(kL^2)}\}
 =\frac{1}{2n}\min\{kL,\sqrt{dk}\}.
\]

\topic{A fixed order.}
Take \(t=\min\{d,\max\{2,\lceil L\rceil\}\}\), with
\(D\gtrsim p\min\{t,L\}\). For \(d\le L\), one block gives a lower
bound of order \(pd/\sqrt k=d\sqrt k/(2n)\).
For \(d>L\), we have \(s\asymp\min\{k,d/L\}\), giving
\[
 pL\min\{1,\sqrt{d/(kL)}\}
 =\frac{1}{2n}\min\{kL,\sqrt{dkL}\}.
\]
Together with the two-feature bound, these estimates prove
Theorem~\ref{thm:minimax}. All constants are independent of \(n,d,M\).

\section{Choosing among rules that fit the data}\label{app:erm}

Let \(B_{n,d}(M)\) be the supremum of the expected importance error
\(\E\|I_P(h)-I_P(h_*)\|_1\) over the experiments in~\eqref{eq:experiment},
true rules and consistent choices of \(h\in\HH\).
With \(q=k/n\) as in~\eqref{eq:k}, we show that even uniform choice
attains the worst-case rates
\begin{equation}\label{eq:worst}
 B_{n,d}^{\sha}(M)\asymp q\min\{\sqrt d,L\},\qquad
 B_{n,d}^{\ord}(M)\asymp q\min\{d,L\},\qquad d\ge2 .
\end{equation}
The upper bounds are~\eqref{eq:plain}. The construction below also
separates prediction and importance estimation for a single distribution and class.
Bousquet et al.~\cite{BHMZ} distinguish best and worst empirical risk
minimizers for prediction. Yan and Zhang~\cite[pp.~2--3]{YZ} show in
fairness auditing how a statistic of the true rule can be estimated
accurately while varying widely over consistent rules.

\subsection{Many rules, two contribution vectors}
Take two balanced rules \(h_0,h_1\) on \(d\) features from
Appendix~\ref{app:dim}. They disagree with probability \(p=q/2\).
Choose them so that the distance \(D=\|I_0-I_1\|_1\) between their
contribution vectors has the order of the corresponding rate in~\eqref{eq:worst}.
Append the same independent uniform \(W\in\mathbb F_2^k\) to each
feature. Each of the \(2^k\) parameters \(\theta\in\mathbb F_2^k\)
specifies a rule that predicts \(h_{\theta\cdot W}(X)\), with the dot
product taken modulo two. For \(\theta=0\) the contribution vector is \(I_0\).
For every other \(\theta\) it is \((I_0+I_1)/2\). Indeed, each nonempty
set reveals \(W\), the bit \(\theta\cdot W\) is then known and is
marginally fair, and both rules are balanced. Apply total variance
as in Appendix~\ref{app:grouped}. Any two distinct candidates disagree
with probability \(a=p/2\).

\subsection{Optimal prediction}
Each observation with \(h_0(X)\ne h_1(X)\) reveals one linear equation in
\(\theta\). All others are uninformative. The consistent parameters
form an affine space. Its size \(N\) depends only on the inputs.
Under a uniform prior the posterior is uniform on this space.
At any test input either all solutions predict the same label or
exactly half predict each label, since a linear functional is constant
or balanced on an affine space. Thus drawing a uniform solution is
Bayes optimal even among arbitrary binary classifiers.

For each true \(\theta\), a uniform solution differs from it with
conditional probability \(1-1/N\). Its expected prediction error is
therefore the same for every \(\theta\). For this class and the law
\(P_X\) of the augmented input, the minimax prediction error is
\[
 r_n(P_X,\HH)=a\,\E(1-1/N)\ge a/4.
\]
Indeed, the expected number of equations is \(np=k/2\). With probability
at least \(1/2\) there are fewer than \(k\), hence \(N\ge2\).

\subsection{Estimating the contribution vector}
Any learner that returns a class member and attains the exact minimax
prediction error must have expected prediction error \(r_n\) at every
\(\theta\), since the uniform average is at least \(r_n\).
At \(\theta=0\) it must choose a nonzero parameter with probability
\(r_n/a\). Its expected importance error there is
\(D r_n/(2a)\ge D/8\), proving~\eqref{eq:worst} by our choice of pair.

Estimating importance requires us to decide only whether \(\theta=0\).
If the data rule out zero, every remaining rule gives the same vector.
Otherwise we give priority to zero, however many other rules fit.

Let \(Q=(1-a)^n\), the probability that a fixed incorrect rule fits
all observations. For this class the minimax importance error satisfies
\[
 \frac{DQ}{4}\le \Risk_n(P_X,\HH)\le\frac{DQ}{2}.
\]
The lower bound follows from
Proposition~\ref{prop:pair} for zero and any nonzero parameter.
For the upper bound use the preference for zero above and choose a
uniform solution otherwise. For \(\theta\ne0\) the importance error is
\(D/2\) when zero fits, an event of probability \(Q\), and zero otherwise.
This preference increases the expected prediction error by at most
\(aQ\), to at most \((1+4Q)r_n\).

Since \(a=k/(4n)\le 1/4\), we have \(e^{-k/3}\le Q\le e^{-k/4}\).
For learners returning a class member, requiring the exact minimax
prediction error can therefore increase the optimal importance error
by a factor exponential in \(k\). Allowing a relative increase of
\(4e^{-k/4}\) in prediction error suffices to attain the optimal
rate for importance estimation.

\section{Learning with a VC class}\label{app:vc}

\subsection{From prediction to importance estimation}

Fix \(P_X\) and a nonempty class \(\HH\) of Borel binary rules on
\(\R^d\) with VC dimension at most \(v\). Write
\(\rho(f,g)=P_X(f\ne g)\). We require predictions to be jointly
measurable in the sample, any random seed and the test input.
We first justify the prediction bound in Corollary~\ref{cor:vc}
when \(\HH\) is uncountable.

Since \(L_1(P_X)\) is separable, \(\HH\) has a countable dense subset
\(\HH_0\) in \(\rho\). For any fixed true rule \(h_*\), choose \(g_j\in\HH_0\)
with \(\rho(g_j,h_*)\le 2^{-j}\). On any fixed number \(s\) of independent
draws, the probability of a disagreement between \(g_j\) and \(h_*\)
is at most \(s2^{-j}\). The sum over \(j\) is finite. Thus almost surely
all sufficiently large \(j\) give the correct labels on all \(s\) inputs.

With \(m\) training observations, use the one-inclusion algorithm
of Haussler, Littlestone and Warmuth~\cite{HLW} on \(\HH_0\).
For a countable class its predictions can be chosen measurably.
Order the distinct inputs, including the test input, lexicographically.
The set of labelings realized on them is measurable since membership
of each labeling is a countable union of Borel conditions. For each
such set, fix an orientation of the one-inclusion graph with maximum
out-degree at most \(v\)~\cite[Theorem~6]{OIG}. Predict zero on
unrealizable data. For any \(g_j\) the expected prediction error is at most
\(v/(m+1)\)~\cite[Eq.~(3)]{OIG}. Under a coupling with the same \(m+1\) inputs,
replacing \(g_j\) by \(h_*\) changes this probability by at most
\((m+1)2^{-j}\). Passing to the limit proves the same guarantee for
\(h_*\).

We may even use a consistent member of \(\HH_0\) in the correction.
Let \(f\) be the preceding classifier and let \(V_0\) consist of the
rules in \(\HH_0\) that fit the training sample. For each \(h_*\), almost
surely \(h_*\) lies in the closure of \(V_0\) in \(\rho\). Take the first
\(h\in V_0\) in a fixed enumeration with
\(\rho(h,f)\le\inf_{g\in V_0}\rho(g,f)+1/(m+1)\).
Then \(\rho(h,h_*)\le 2\rho(f,h_*)+1/(m+1)\).
This selection is measurable since \(P_X\) is known and the search
is countable. We may fix versions of the conditional means for these
rules in advance. On the null event that \(V_0\) is empty we use a
fixed rule. All consistency statements here hold almost surely for
each \(h_*\).

\subsection{One consistent rule for both tasks}\label{app:joint}

Asilis et al.~\cite[Observation~10]{Asilis} project a classifier onto
\(\HH\) when the input distribution is known. We restrict the choice
to consistent rules and compare both predictions and contribution vectors.

Let \(q=k/n\) and let \(R\) denote the rate in~\eqref{eq:minimax}
for the chosen convention. Let \(f\) have expected prediction error
\(O(q)\) and \(\widehat I\) have expected importance error \(O(R)\).
They may use the same sample. Define \(V_0\) using the full sample and put
\[
 C(g)=\frac{\rho(g,f)}{q}+\frac{\|I_P(g)-\widehat I\|_1}{R}.
\]
Choose the first \(h^\dagger\in V_0\) with
\(C(h^\dagger)\le\inf_{g\in V_0}C(g)+1\).
Theorem~\ref{thm:sum} gives continuity of \(I_P\) in \(\rho\), so
\(\inf_{g\in V_0}C(g)\le C(h_*)\) almost surely. By the triangle inequality,
\[
 \frac{\rho(h^\dagger,h_*)}{q}
 +\frac{\|I_P(h^\dagger)-I_P(h_*)\|_1}{R}
 \le C(h^\dagger)+C(h_*)\le 2C(h_*)+1.
\]
Taking expectations gives both rates since \(\E C(h_*)=O(1)\).

\subsection{The cost of an arbitrary consistent choice}\label{app:vcerm}

To bound the importance error of an arbitrary consistent classifier,
let \(B^{\rm VC}_{n,d}(v)\) be the supremum of
\(\E\|I_P(h)-I_P(h_*)\|_1\) over the experiments of
Corollary~\ref{cor:vc}, true rules and measurable choices of a
consistent \(h\in\HH\). With \(a_d=\sqrt d\) for Shapley values and
\(a_d=d\) for a fixed order, we have
\begin{equation}\label{eq:VCworst}
 B^{\rm VC}_{n,d}(v)\asymp qL\min\{a_d,L\},
 \qquad k=\min\{n,v\},\quad q=k/n,\quad L=\ln(e/q).
\end{equation}
Even uniform choice among consistent rules of a finite class can
incur this error. With \(v=1\) and two features the expected importance
error can be of order \((\ln n)/n\) although the minimax rate is \(1/n\).

\topic{Upper bound.}
The usual VC bound gives \(\E p(h)\lesssim qL\)
\cite[Eq.~(1)]{OIG}. To see this directly, assume \(v\le n\).
If \(p(h)>z\ge 8/n\), an independent sample of size \(n\) contains at
least \(nz/2\) mistakes with conditional probability at least \(1/2\)
by Chebyshev's inequality. Randomly split the \(2n\) examples into two
halves. Conditional on the pooled inputs and the random seed, apply
Sauer's lemma. For a fixed true rule there are at most
\((2en/v)^v\) distinct sets of mistakes. For each set of size at least
\(nz/2\), the probability that all mistakes fall in the second half
is at most \(2^{-nz/2}\). Thus
\(\PP\{p(h)>z\}\le 2(2en/v)^v2^{-nz/2}\). Integrating this bound
truncated at one gives the claim, which is immediate for \(v>n\).
Proposition~\ref{prop:dimension} bounds the expected importance error
by a constant times \(a_d qL\). Concavity of \(\Omega\) also gives
\(\E\Omega(p(h))\lesssim L\Omega(q)\le qL^2\).

\topic{Lower bound.}
We give the learner many opportunities to change the fitted rule
where no label contradicts the change. Put
\[
 m=\lceil\sqrt{n/k}\rceil,\qquad N=km,\qquad
 p=\frac{\ln(em)}{4m}.
\]
Take two balanced rules \(h_0,h_1\) on \(d\) features from
Appendix~\ref{app:dim} that disagree with probability \(p\). The
\(\ell_1\) distance between their contribution vectors is
\(D\asymp p\min\{a_d,L\}\) since \(1+\ln(1/(2p))\asymp\ln(em)\asymp L\).
As in Appendix~\ref{app:grouped}, append the same independent index
\(J\), uniform on \(\{1,\ldots,N\}\), to every feature. Partition these
indices into \(k\) groups of size \(m\). A rule \(g_A\) uses \(h_1\)
when \(J\in A\) and \(h_0\)
otherwise, where \(A\) contains at most one index per group.
Extend all rules by zero outside the finite support. The class
shatters a set of one disagreement point per group. Two such points
in the same group either switch together or cannot both switch, so
the VC dimension is \(k\).

Let the true rule be \(g_\varnothing\). Since each nonempty subset reveals
\(J\) and both rules are balanced, the calculation in
Appendix~\ref{app:grouped} gives
\(\|I_P(g_A)-I_P(g_\varnothing)\|_1=|A|D/N\).
An index is available for inclusion in \(A\) unless it occurs together
with a disagreement in the sample. In one group let \(U\) count the
available indices. Since \(n\le km^2\),
\[
 \E U=m(1-p/N)^n\ge m\exp(-2np/N)\ge\sqrt{m/e}.
\]
Two distinct indices both remain available with probability
\((1-2p/N)^n\le (1-p/N)^{2n}\). Hence \(\Var(U)\le\E U\) and
\(\PP(U>0)\ge(\E U)^2/\E U^2\gtrsim 1\). Given the sample, uniform
choice among consistent rules selects one index from this group
with probability \(U/(1+U)\). Thus \(\E|A|\gtrsim k\), giving
expected importance error at least a constant times \(D/m\). Moreover
\(\E p(g_A)=p\,\E|A|/N\asymp p/m\asymp qL\). This proves
\eqref{eq:VCworst} and shows that the same choice already incurs a
factor \(L\) in prediction error.

\section{When the input distribution is unknown}\label{app:unknown}

If we estimate \(I(T)\) from unlabeled inputs, the triangle
inequality and Theorem~\ref{thm:sum} give, for \(p\le1/2\),
\[
 \|\widehat I(T)-I(Y)\|_1
 \le \|\widehat I(T)-I(T)\|_1+\|I(T)-I(Y)\|_1
 \le \|\widehat I(T)-I(T)\|_1+\omega(p).
\]
Knowing \(P_X\) lets us set the first term to zero. With only a finite
sample of inputs, this term can be large even when \(p=0\).

Suppose there are two features and we know the true rule
\(h_*(X)=\mathbf 1\{X_2\ge 1/2\}\).
We also know that both features are uniform on \([0,1]\) and
that their joint density is bounded by two. Let \(\mathcal P\) be
the class of all such input distributions. Given any finite number
\(m\) of independent inputs, the minimax importance error for Shapley values is
\begin{equation}\label{eq:unknown}
 \inf_{\widehat I}\sup_{P_X\in\mathcal P}
 \E\|\widehat I-I_P^\sha(h_*)\|_1=\frac18 .
\end{equation}
Observing any of the labels gives no further information, since
we can compute them from the inputs.

\begin{proof}
Put \(w=\Var(\E[Y\mid X_1])\). When \(X_1\) is observed first, its
contribution is \(w\). When it follows \(X_2\), the label is already
known and its contribution is zero. Thus
\[
 I_P^\sha(h_*)=(w/2,\,1/4-w/2),\qquad 0\le w\le1/4 .
\]
The midpoint \((1/16,3/16)\) of the two extreme vectors has importance error
\(|w-1/8|\le1/8\).

We use a construction familiar from Bayes error estimation
\cite{ADG}. Until an interval is visited twice, a random table of
fixed labels can look like independent noise.
Under \(P_\perp\) the two features are independent and \(w=0\). To construct
the alternatives, divide the unit interval for \(X_1\) into \(K\ge m\)
equal intervals, then divide each in half. For a uniform \(X_1\),
let \(J\in\{1,\ldots,K\}\) index its interval and let \(B\in\{0,1\}\)
specify the half. For a fixed \(\theta\in\{0,1\}^K\), draw \(X_2\) uniformly
from the half of \([0,1]\) indexed by \(B+\theta_J\) modulo two.

Under each such \(P_\theta\), both marginals are uniform and the joint
density takes only the values zero and two. The label is determined
by \(X_1\), so \(w=1/4\). The two contribution vectors are therefore
\(1/4\) apart in \(\ell_1\).

Give probability \(1/2\) to \(P_\perp\). Otherwise draw independent fair
bits \(\theta_j\) once for the entire sample and use \(P_\theta\).
Let \(E\) be the event that the \(m\) indices \(J\) are distinct.
Its probability is the same under every law. On \(E\) each observation
uses a fresh bit, so averaging over the bits gives exactly the
conditional sample law under \(P_\perp\). As in Proposition~\ref{prop:pair},
the conditional expected importance error is at least half the distance
between the vectors. The minimax importance error is thus at least
\[
 \frac18\PP(E)\ge\frac18\left(1-\frac{m(m-1)}{2K}\right).
\]
Letting \(K\) tend to infinity at fixed \(m\) proves~\eqref{eq:unknown}.
\end{proof}

For a fixed partition the sample will eventually revisit its intervals.
At each sample size, however, we can choose a partition so fine
that a repeat is unlikely. This rules out uniform consistency over \(\mathcal P\).

\end{document}